\documentclass{article}

\usepackage[T1]{fontenc}
\usepackage{microtype}
\usepackage{graphicx}
\usepackage{float}
\usepackage{subcaption}
\usepackage{booktabs}
\usepackage{tabularx}
\usepackage{tcolorbox}
\usepackage{hyperref}
\usepackage{xurl}
\usepackage{amsmath}
\usepackage{amssymb}
\usepackage{mathtools}
\usepackage{amsthm}
\usepackage[capitalize,noabbrev]{cleveref}

\usepackage[preprint]{icml2027}

\definecolor{citationblue}{HTML}{236589}
\hypersetup{linkcolor=citationblue,citecolor=citationblue,urlcolor=black}

\icmltitlerunning{KVSteer: Configuration-Aware KV Cache Allocation}

\begin{document}

\twocolumn[
  \icmltitle{KVSteer: Configuration-Aware Mixed-Precision KV Cache Allocation for Sparse
    MoE Models}

  \begin{icmlauthorlist}
    \icmlauthor{An He}{xidian}
    \icmlauthor{Yao Wang}{xidian}
    \icmlauthor{Yufei Chen}{xidian}
    \icmlauthor{Haibin Zhang}{xidian}
  \end{icmlauthorlist}
  \icmlaffiliation{xidian}{Xidian University}

  \icmlkeywords{Mixture-of-Experts, KV Cache, Routing}

  \vskip 0.3in
]

\printAffiliationsAndNotice{}

\begin{abstract}
Cross-layer mixed-precision quantization redistributes a fixed key-value (KV) cache
  budget across layers to mitigate performance losses from low-bit compression.
Most existing methods prioritize layers by local reconstruction error or static
  estimates of layer sensitivity.
In sparse mixture-of-experts (MoE) models, we find that layer groups with larger
  reductions in local KV error do not always yield larger end-to-end functional gains.
Precision changes can also alter downstream expert selection, amplifying or eroding
  these gains.
More importantly, even when the cache budget is fixed, raising the precision of
  the same layer group can reduce functional loss in one configuration and increase
  it in another.
These findings shift our focus from estimating the sensitivity of individual layer
  groups to optimizing functional performance over complete configurations.
We propose \mbox{KVSteer}, a certified adaptive functional search method.
\mbox{KVSteer} uses functional feedback from natural execution to guide precision
  swaps between layer groups and reduces search costs through shared-prefix reuse
  and certified candidate elimination.
On each of the six sparse MoE models we evaluate, \mbox{KVSteer} yields lower
  average KL divergence than precision allocation based on local sensitivity.
In our main experiments, \mbox{KVSteer} achieves the highest average downstream task
  score at all three budgets and reduces average KL divergence by 7.2\% relative
  to the strongest baseline at 5~bits.
\mbox{KVSteer} also achieves a $3.31\times$ forward-pass speedup while preserving
  the search results.
\end{abstract}

\edef\savedbrokenpenalty{\the\brokenpenalty}
\section{Introduction}
\label{sec:introduction}

Sparse MoE models scale capacity through sparse activation.
This computational sparsity does not directly reduce KV cache memory
  use during autoregressive inference.
Low-bit quantization reduces cache memory, but a uniform bit width cannot exploit
  differences in layer sensitivity to quantization.
Cross-layer mixed-precision quantization can use memory saved in some layers to
  raise precision in others, potentially improving functional performance at no
  extra cache cost.

\begingroup
\setlength{\intextsep}{5pt}
\begin{figure}[H]
\centering
\includegraphics[width=\columnwidth]{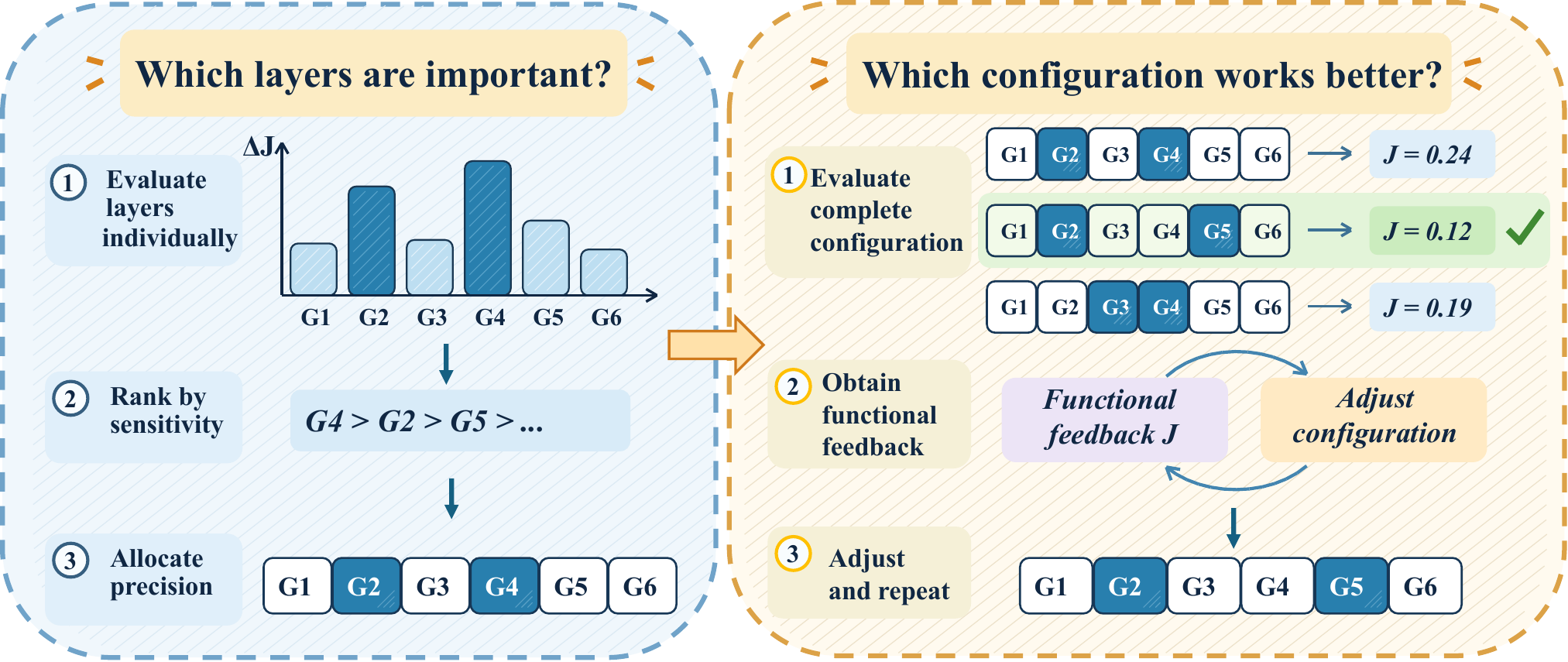}
\caption{Layer-wise sensitivity ranking and configuration-level
  functional optimization for mixed-precision allocation.}
\label{fig:intro-overview}
\end{figure}
\endgroup

Realizing this benefit hinges on identifying the layers that should receive
  higher precision.
Some KV-cache methods rank precision increases by reductions in
  local KV reconstruction error.
In sparse MoE models, however, we find that greater local numerical recovery need
  not yield a larger end-to-end functional gain.
We also find that changing KV precision can alter downstream expert routing,
  which can amplify or erode a promotion's functional gain.
Mixed-precision allocation selects layer groups jointly, and each change in
  precision alters the configuration for subsequent promotions.
We find that even at equal cache budgets, promoting the same group can reduce
  functional loss in one configuration and increase it in another.
Thus, even rankings based on measured functional gains can become invalid as
  allocation proceeds.

We therefore optimize functional performance directly over complete precision
  configurations.
Group interactions make it difficult to infer the net gain of a precision swap from separate
  promotion and demotion estimates. Limited calibration data further complicate comparisons
  between closely matched configurations. As the configuration evolves, the search must
  repeatedly compare new candidates. Full evaluation requires numerous forward passes, while
  premature pruning risks discarding beneficial swaps.

We propose \mbox{KVSteer}, a certified adaptive functional search method for KV-cache
  precision allocation in sparse MoE models.
Under natural execution, \mbox{KVSteer} measures functional loss by how far the
  output distribution deviates from that obtained with an unquantized KV cache.
Its objective accounts for uncertainty in paired gain estimates.
The search generates candidates through budget-preserving swaps of layer groups.
It predicts each swap's net gain from the candidate's functional responses relative
  to the current configuration and adjusts the evaluation order as observations
  accumulate.
For exact feedback at lower cost, it reuses the state up to the first layer
  where precision differs and replays the network from that layer onward.
Nonnegative functional losses and a monotone configuration score allow \mbox{KVSteer}
  to derive deterministic lower bounds from partial observations and prune inferior
  candidates early.
The search updates the configuration based on certified comparisons until no layer-group
  swap meets the improvement criterion.
Our main contributions are as follows.
\begin{list}{\textbullet}{%
  \setlength{\leftmargin}{10pt}%
  \setlength{\labelwidth}{6pt}%
  \setlength{\labelsep}{4pt}%
  \setlength{\topsep}{1pt}%
  \setlength{\partopsep}{0pt}%
  \setlength{\itemsep}{0pt}%
  \setlength{\parsep}{0pt}%
}
  \item We show that in sparse MoE models, local KV recovery does not always align
    with end-to-end functional gains and that these gains depend on the configuration.
    We thus shift mixed-precision allocation from estimating layer-group sensitivity
    to optimizing functional performance over complete KV-cache configurations.
  \item We propose \mbox{KVSteer} to guide precision search with functional feedback
    from the current configuration. Exact evaluation and certified comparisons reduce
    search cost. KVSteer stops when no layer-group swap meets the improvement criterion.
  \item \mbox{KVSteer} improves functional fidelity over local sensitivity-based allocation
    across six sparse MoE models and achieves the highest average downstream task scores
    at all three evaluated budgets, reducing average KL by up to 7.2\% relative to the
    strongest baseline.
\end{list}


\section{Related Work and Background}
\label{sec:related-work}

\subsection{Precision Valuation and Allocation in KV-Cache Quantization}
\label{sec:kv-precision-allocation}

Low-bit quantization reduces KV-cache memory, which grows linearly with sequence length and
  concurrency during autoregressive inference.
\mbox{KIVI~\citep{liu2024kivi}}, KVQuant~\citep{hooper2024kvquant}, SKVQ~\citep{duanmu2024skvq},
  and RotateKV~\citep{su2025rotatekv} use fine-grained quantization, outlier handling,
  or rotations to limit accuracy loss at a uniform bit width.
AQUA-KV predicts keys and values across layers and quantizes the prediction
  residuals~\citep{shutova2025aquakv}.
MiKV and ZipCache allocate precision by token importance~\citep{yang2024mikv,he2024zipcache}.
Within layers, ChanMix and MixKVQ allocate precision according to channel sensitivity
  and query relevance~\citep{liao2026chanmix,zhang2026mixkvq}.
\mbox{RateQuant} allocates bits across attention heads using a separate rate--distortion
  curve for each quantizer~\citep{zuo2026ratequant}.

Transformer layers also differ in their sensitivity to KV quantization.
Choosing bit widths across layers or blocks is a discrete optimization problem
  under a memory budget.
KVTuner~\citep{li2025kvtuner} uses multi-objective search to balance accuracy and
  memory across layers.
KVmix~\citep{li2026kvmix} estimates layer importance from gradients, while
  PM-KVQ~\citep{liu2026pmkvq} and NVIDIA AutoQuant KV~\citep{nvidia2026autoquantkv}
  use sensitivity scores in integer programs.
Across search strategies, allocation quality depends on how well a method estimates
  configuration gains. The large space and cost of direct evaluation lead some dense-model
  methods to approximate gains with local errors or static, additive layer sensitivities.

\begin{figure*}[!t]
\centering
\begin{minipage}[t]{0.48\textwidth}
\vspace{0pt}
\centering
\includegraphics[width=\linewidth]{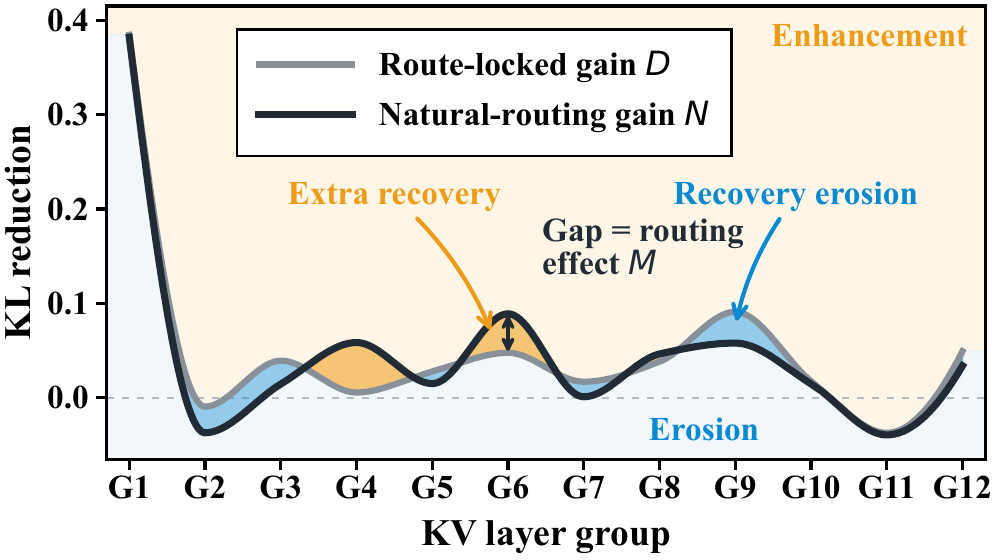}
\caption{Routing amplification and erosion (GSM8K, $n=32$).}
\label{fig:routing-mediated-profile}
\end{minipage}
\hfill
\begin{minipage}[t]{0.48\textwidth}
\vspace{0pt}
\centering
\includegraphics[width=\linewidth]{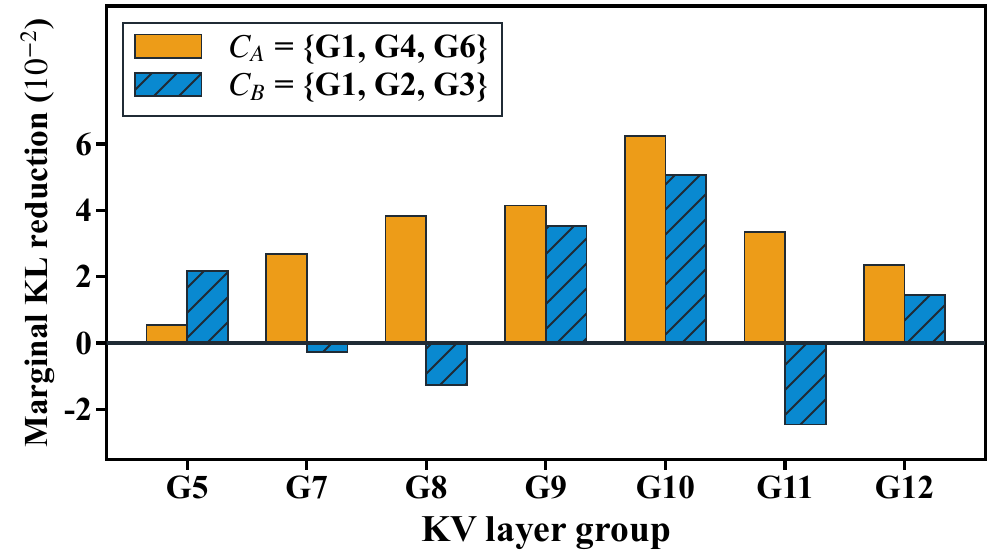}
\caption{Promotion gains by configuration (GSM8K, $n=32$).}
\label{fig:context-dependent-upgrades}
\end{minipage}
\end{figure*}

\subsection{Conditional Execution in Sparse MoE Models}
\label{sec:moe-conditional-execution}

Dense Transformers follow the same computation path for every token. Sparse MoE models
  select experts dynamically from each token's hidden state.
In Switch Transformer~\citep{fedus2022switch}, Mixtral~\citep{jiang2024mixtral}, and
  DeepSeekMoE~\citep{dai2024deepseekmoe}, a top-$k$ router selects the active experts.
Quantization can change these selections. \mbox{VSRAQ} aligns routing scores and expert
  rankings to preserve routing decisions after quantization~\citep{park2026vsraq}.
Attention updates hidden states using the cached keys and values, so KV quantization can
  also change downstream expert selection.
MoEZip uses routing sensitivity to guide KV-cache eviction~\citep{kim2026moezip}.

Sparse MoE quantization research has focused mainly on expert weights, using parameter
  sensitivity, expert activation patterns, and input--expert affinities to allocate
  precision~\citep{huang2025mixturecompressor,chen2025moequant,duanmu2025mxmoe,deng2026gemq}.
\citet{yang2026measure} show that routing changes induce nonadditive interactions among
  expert weight quantization errors and jointly adjust expert precision to reduce
  functional loss.
Expert weights are static. KV caches grow with the input, so quantization can affect
  later expert routing through attention. Can valuation methods for dense models capture
  the functional gains of KV precision changes in sparse MoE models?

\section{Functional Response and Configuration Dependence in Mixed-Precision Allocation}
\label{sec:routing-effects}

We measure the end-to-end gain of a KV promotion and how it depends on the precision of
  other layer groups.


\subsection{Functional Response to Precision Changes}
\label{sec:ranking-comparison}
\label{sec:routing-enhancement-erosion}

We test whether local recovery predicts end-to-end gain by ranking groups by KV error
  and KL reductions.

We partition the 48 Transformer layers of Qwen3-30B-A3B-Instruct-2507-FP8
  \citep{qwen2025qwen3} into 12 groups
  of four consecutive layers each (G1 through G12).
Starting from an all-Q4 KV cache, we promote one group at a time to Q8 while keeping the
  model weights fixed.
We measure local numerical recovery by the reduction in KV reconstruction error during
  prefill and decode separately.
To measure functional recovery, we compute the KL divergence from the reference output
  distribution with an unquantized KV cache to the model's output distribution under
  natural execution.
KL reduction measures functional gain.

\begin{table}[!b]
\setlength{\extrarowheight}{2pt}
\centering
\caption{Top three layer groups by metric on GSM8K.}
\label{tab:ranking-top3}
\definecolor{rankG1}{HTML}{226B96}
\definecolor{rankG2}{HTML}{4F8FB5}
\definecolor{rankG3}{HTML}{83B2CE}
\definecolor{rankG4}{HTML}{B1D2E5}
\definecolor{rankG6}{HTML}{DCEAF3}
\definecolor{rankInk}{HTML}{17364A}
\newcommand{\rankbadge}[3]{\tcbox[on line,colback=#1,colframe=#1,coltext=#2,boxrule=0pt,%
  arc=1pt,boxsep=0pt,left=0pt,right=0pt,top=4pt,bottom=4pt]{\makebox[24pt][c]%
  {\large$\boldsymbol{#3}$}}}
\newcommand{\rankarrow}{\hspace{1.5pt}$\rightarrow$\hspace{1.5pt}}
\renewcommand{\tabularxcolumn}[1]{m{#1}}
\renewcommand{\arraystretch}{1.15}
\small
\begin{tabularx}{\columnwidth}{@{}>{\hsize=1.12\hsize\raggedright\arraybackslash}%
  X>{\hsize=.88\hsize\centering\arraybackslash}X@{}}
\toprule[0.65pt]
\textbf{\normalsize Ranking Metric} & \textbf{\normalsize Top-3 Layer Groups} \\
\midrule[0.45pt]
KV Reconstruction Error\newline Reduction (Prefill) &
  \rankbadge{rankG1}{white}{G1}\rankarrow\rankbadge{rankG3}{rankInk}{G3}%
  \rankarrow\rankbadge{rankG2}{white}{G2} \\[4pt]
KV Reconstruction Error\newline Reduction (Decode) &
  \rankbadge{rankG1}{white}{G1}\rankarrow\rankbadge{rankG3}{rankInk}{G3}%
  \rankarrow\rankbadge{rankG6}{rankInk}{G6} \\[4pt]
Output KL Reduction & \rankbadge{rankG1}{white}{G1}\rankarrow\rankbadge{rankG6}{rankInk}%
  {G6}\rankarrow\rankbadge{rankG4}{rankInk}{G4} \\
\bottomrule[0.65pt]
\end{tabularx}
\end{table}

Table~\ref{tab:ranking-top3} shows the top three groups under each metric, ranked by
  the mean reduction over 32 GSM8K inputs.
All three rankings place G1 first, but the local and functional rankings diverge at
  the second position.
G3 ranks second for both prefill and decode reconstruction error reduction, yet only
  ninth for functional gain (Appendix~\ref{app:full-rankings}).
For rankings on three other models, see Appendix~\ref{app:cross-model-rankings}.

KV quantization can alter downstream expert selection through attention. To examine how
  routing affects promotion gains, we compare natural execution (\emph{Natural}) with a
  fixed-routing control (\emph{Route-lock}). Both use natural routing during prefill. During
  decoding, Natural selects experts based on current hidden states, while Route-lock reuses
  the all-Q4 baseline's expert selections.
Let $S$ denote the set of groups at Q8.
We write $N(S)$ and $D(S)$ for the mean reductions in output KL relative to the all-Q4
  baseline under Natural and Route-lock, respectively.
We measure the difference as $M(S)=N(S)-D(S)$. Its sign indicates whether natural
  routing amplifies or erodes the gain.

Figure~\ref{fig:routing-mediated-profile} shows that promoting G4 reduces mean output KL
  by 0.0586 under Natural and by 0.0056 under Route-lock, giving $M(\{G4\})=+0.0530$.
For G9, the reduction is smaller under Natural (0.0580) than under Route-lock (0.0911),
  giving $M(\{G9\})=-0.0331$.
We call the first effect routing amplification and the second routing erosion.
Appendix~\ref{app:routing-effects} extends this analysis to other datasets and models.
Changes in routing can amplify or erode promotion gains and thereby change the relative
  priorities of layer groups.
Together with the ranking discrepancy, these results suggest that end-to-end functional
  gain under natural execution measures the value of a promotion more directly than local
  KV reconstruction error does.


\subsection{Configuration-Dependent Functional Gains}
\label{sec:configuration-dependence}

Even with end-to-end functional gains as a measure of a group's promotion value, we still
  need to determine whether that gain is independent of other groups' precisions.
We construct different background configurations and compare the gain from promoting the
  same group across them.
Let $\mathcal L(S)$ denote the mean KL divergence from the unquantized-KV reference
  distribution to the output distribution of configuration $S$ under natural execution.
For a group $g\notin S$, we define its functional gain under background $S$ as
  $\Delta_g(S)=\mathcal L(S)-\mathcal L(S\cup\{g\})$.
We construct two backgrounds with the same precision budget.
In $C_A$, we assign Q8 to the top three groups by functional gain in
  Table~\ref{tab:ranking-top3}.
In $C_B$, we use the top three by prefill reconstruction error reduction.
The resulting sets of Q8 groups are $C_A=\{G1,G4,G6\}$, $C_B=\{G1,G2,G3\}$.
Seven groups remain at Q4 in both backgrounds (G5 and G7 through G12).
We promote each group to Q8 in turn and compare its gains $\Delta_g(C_A)$ and
  $\Delta_g(C_B)$.

As Figure~\ref{fig:context-dependent-upgrades} shows, the two rankings of the seven groups
  by mean gain have a Spearman correlation of only $0.321$.
The mean gains of G7, G8, and G11 even change sign across backgrounds.
For example, promoting G11 to Q8 reduces mean output KL by 0.0335 under $C_A$ but
  increases it by 0.0246 under $C_B$.
Even when measured end to end, the functional gain of a promotion depends on the
  background configuration.
A ranking under one configuration may therefore fail to transfer to another.
See Appendix~\ref{app:two-background-gains} for other datasets and
  Appendix~\ref{app:cross-model-context} for other models.

\begin{figure*}[t]
\centering
\includegraphics[width=\textwidth]{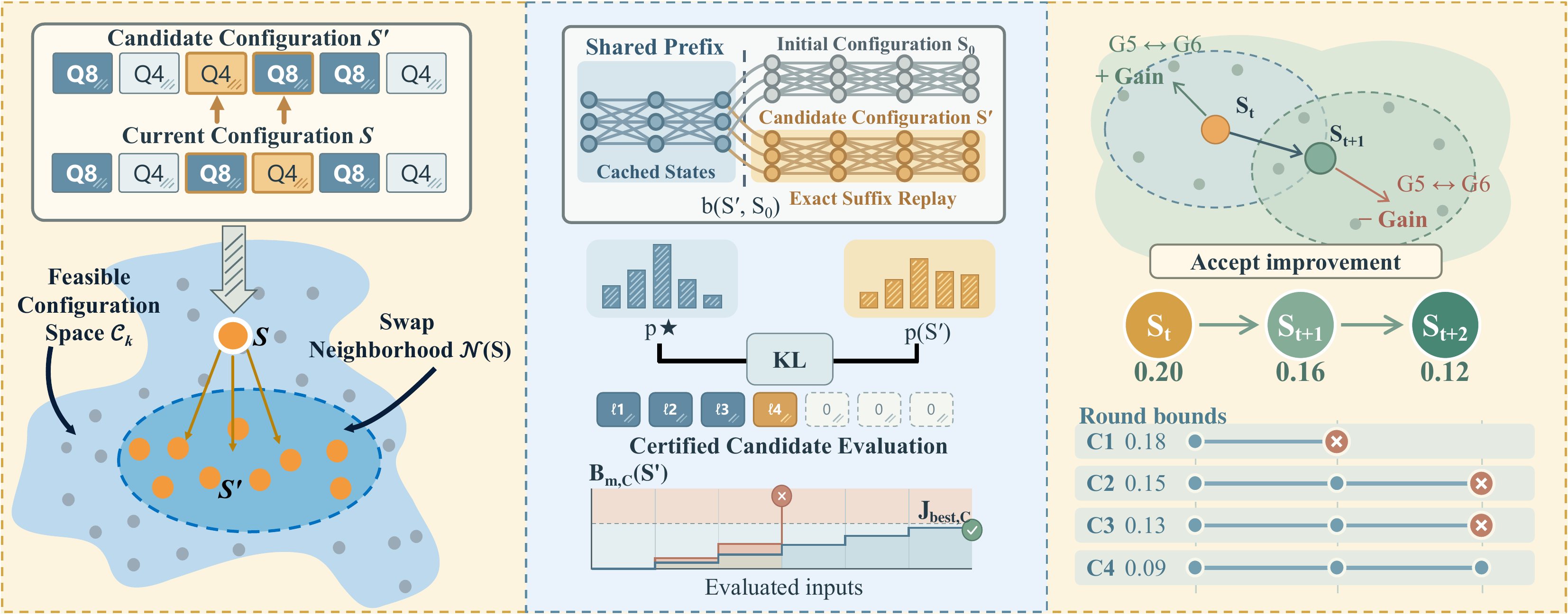}
\caption{Overview of KVSteer.}
\label{fig:method-overview}
\end{figure*}

\subsection{End-to-End Functional Response and Conditional~Interactions}
\label{sec:conditional-interactions}

Our experiments show that local numerical recovery can diverge from end-to-end functional
  recovery and that the gain of a layer group depends on the configuration.
To explain both observations, we examine how changes in model outputs translate into
  functional gains.
For a given input and a position along a fixed output prefix, let $p^\star$ be the
  reference distribution with an unquantized KV cache.
Let $\mathbf z_S$ and $p_S=\operatorname{softmax}(\mathbf z_S)$ denote the logits and
  predictive distribution under natural execution with configuration $S$.
Promoting group $g\notin S$ changes the logits by
  $\delta\mathbf z_g(S)=\mathbf z_{S\cup\{g\}}-\mathbf z_S$.
The resulting reduction in KL divergence admits the exact decomposition
  (Appendix~\ref{app:exact-functional-response})
\begin{equation}
\begin{aligned}
\delta_g^{\mathrm{func}}(S)
  &=D_{\mathrm{KL}}(p^\star\Vert p_S)
    -D_{\mathrm{KL}}(p^\star\Vert p_{S\cup\{g\}})\\
  &=\underbrace{(p^\star-p_S)^\top\delta\mathbf z_g(S)}_{\text{correction alignment}}
    -\underbrace{D_{\mathrm{KL}}(p_S\Vert p_{S\cup\{g\}})}_{\text{curvature penalty}}.
\end{aligned}
\label{eq:functional-response}
\end{equation}

In Equation~\eqref{eq:functional-response}, the correction alignment measures how much the
  logit change corrects the current prediction error, and the curvature penalty captures
  the nonnegative cost of that change.
A promotion reduces KL loss only when the alignment exceeds the penalty.
The reduction in local KV reconstruction error measures neither term directly.
In sparse MoE models, a precision change can also alter downstream expert selection,
  affecting the logit response and the resulting gain.
Greater local recovery can therefore yield a smaller end-to-end functional gain
  (Appendix~\ref{app:local-functional-analysis}).

Both the residual $p^\star-p_S$ and the logit response $\delta\mathbf z_g(S)$ in
  Equation~\eqref{eq:functional-response} depend on the background $S$.
Changing the precision of other groups can alter the error that the promotion must
  correct as well as the change in logits that promoting $g$ produces.
The functional gain of a group varies with the precision configuration because it
  measures the marginal response to promoting that group.
This dependence also appears in interactions between groups.
For two distinct groups $g,h\notin S$, we measure the gain of promoting $g$ before and
  after promoting $h$ and define their interaction as
\[I_{g,h}(S)=\Delta_g(S\cup\{h\})-\Delta_g(S).\]
If gains were additive, promoting $h$ would leave the gain of $g$ unchanged, giving
  $I_{g,h}(S)=0$.
In the pairwise experiments (Appendix~\ref{app:configuration-coverage},
  Table~\ref{tab:configuration-coverage}), the mean gain of the same promotion can
  change sign depending on which other group is already at high precision.
These sign reversals imply nonzero interactions.
As shown in Appendix~\ref{app:interaction-implications}, such interactions rule out
  expressing the functional gain of every configuration as a sum of fixed per-group gains.

\section{KVSteer: Certified Adaptive Functional~Search}
\label{sec:method}

Section~\ref{sec:routing-effects} shows that local numerical recovery does not reliably
  predict the functional gain of promoting a layer group. Even rankings based on functional
  gains can become outdated as interactions between groups change their relative value
  across configurations. We therefore optimize complete precision configurations using
  functional feedback collected under natural execution throughout the search.

We introduce KVSteer, a certified adaptive functional search method
  (Figure~\ref{fig:method-overview}). KVSteer iteratively adjusts precision through
  budget-preserving layer-group swaps, using observed functional responses to guide the
  search. Shared-prefix reuse and certified candidate pruning reduce the cost of repeated
  evaluations.

\subsection{Configuration-Level Functional Objective}
\label{sec:functional-objective}

\textbf{Search space and budget constraint.}
We partition the model's $L$ Transformer layers into $G=L/r$ groups of $r$ consecutive
  layers each and denote the set of groups by $\mathcal G$.
Each group stores its KV cache at either low precision $q_L$ or high precision $q_H$.
The set of high-precision groups $S\subseteq\mathcal G$ thus uniquely specifies the
  entire configuration.

A budget of $k$ high-precision groups defines the feasible set
  $\mathcal C_k=\{S\subseteq\mathcal G\mid |S|=k\}$.
Mixed-precision allocation amounts to finding the configuration in $\mathcal C_k$ with
  the best functional performance.

\textbf{End-to-end functional loss.}
We measure functional performance by the discrepancy between the configuration's output
  distribution and the reference distribution with an unquantized KV cache.
All configurations follow the same token trajectory for each calibration input, and each
  selects experts according to its own hidden states.
For the $i$th calibration input of task $d$, let $T_{d,i}$ be the number of evaluation
  positions.
The functional loss of configuration $S$ on this input is
  \mbox{$\ell_{S,d,i}=\frac{1}{T_{d,i}}\sum_{t=1}^{T_{d,i}}
  D_{\mathrm{KL}}(p^\star_{d,i,t}\Vert p_{S,d,i,t})$}.
Here $p^\star_{d,i,t}$ and $p_{S,d,i,t}$ are the output distributions at position $t$
  under the unquantized-KV reference and configuration $S$, respectively.
To give all tasks equal weight, we first average the losses within each task and then
  average over the $D$ tasks,
  \mbox{$F(S)=\frac{1}{D}\sum_{d=1}^{D}\frac{1}{n_d}\sum_{i=1}^{n_d}\ell_{S,d,i}$},
  where $n_d$ is the number of calibration inputs for task $d$.

\textbf{Configuration score.}
With limited calibration data, the mean loss $F(S)$ alone may fail to distinguish
  configurations with similar performance.
Direct estimates of loss variability can also reflect intrinsic differences in difficulty
  across inputs.
We use the current search center $C$ as the reference within each round and measure
  the paired gain on each input as
  \mbox{$g_{S\mid C,d,i}=\ell_{C,d,i}-\ell_{S,d,i}$}.
Let $s_{S\mid C,d}$ be the sample standard deviation of these gains within task $d$, with
  $n_d\geq 2$.
Adding the stratified standard error (SE) of the mean paired gain to the mean loss gives
  the Paired-SE score
\begin{equation}
\begin{aligned}
J_C(S) &= F(S)+\operatorname{SE}_C(S),\\
\operatorname{SE}_C(S) &= \frac{1}{D}\sqrt{\sum_{d=1}^{D}\frac{s_{S\mid C,d}^2}{n_d}}.
\end{aligned}
\label{eq:configuration-score}
\end{equation}
When mean losses are similar, this score favors configurations whose estimated gains
  have lower uncertainty.

\textbf{Optimization objective and evaluation cost.}
KVSteer seeks to reduce functional loss over $\mathcal C_k$ through successive precision adjustments.
The feasible set contains $\binom{G}{k}$ configurations, and fully scoring each
  configuration requires a forward pass on every calibration input.

\begin{figure*}[!t]
\centering
\begin{minipage}[t]{0.686\textwidth}
\vspace{0pt}
\centering
\includegraphics[width=\linewidth,height=1.88in]
  {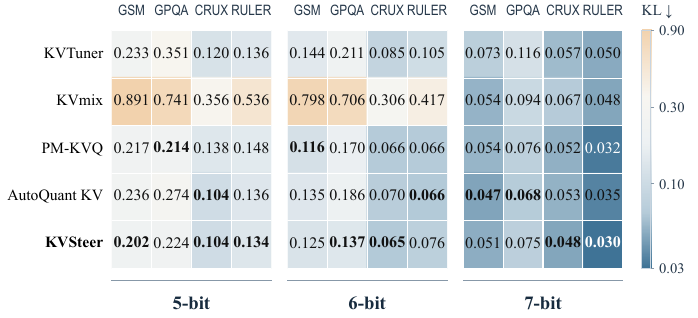}
\caption{Comparison of task-wise natural KL across mixed-precision allocation methods
  under a shared quantization backend and configuration space.}
\label{fig:qwen-common-kl-bits}
\end{minipage}\hfill
\begin{minipage}[t]{0.294\textwidth}
\vspace{0pt}
\centering
\includegraphics[width=\linewidth,height=1.88in]
  {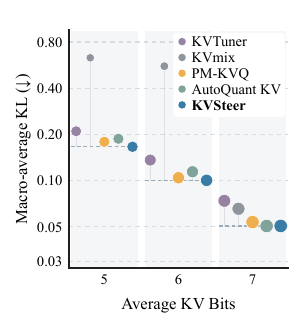}
\caption{Macro-average natural KL by budget (four equal task weights).}
\label{fig:qwen-macro-kl-bits}
\end{minipage}
\end{figure*}

\subsection{Exact Natural Functional Evaluation}
\label{sec:exact-functional-evaluation}

\textbf{Shared-prefix reuse.}
With fixed token trajectories and deterministic execution, configurations share identical
  states before the first layer with differing KV precision. KVSteer identifies that
  boundary from the precision assignments alone, without predicting downstream expert routing.
Let $q_l(S)$ denote the KV-cache precision at layer $l$ under configuration $S$.
For a candidate $S\neq S_0$, the first layer at which it differs from the initial
  configuration $S_0$ is
  $b(S,S_0)=\min\{l\mid q_l(S)\neq q_l(S_0)\}$.
When fully evaluating $S_0$, KVSteer saves the hidden states entering each layer group
  at every prefill and decode position for each calibration input.
To evaluate $S$, KVSteer loads the boundary states and resumes at $b(S,S_0)$.

\textbf{Suffix replay.}
KVSteer replays the suffix during prefill to rebuild the candidate's initial KV cache. At
  each decode step along the fixed token trajectory, it retrieves the cached boundary input
  and replays the suffix, recomputing expert routing and updating the cache.

\textbf{Evaluation equivalence.}
Under deterministic execution, shared-prefix reuse preserves boundary inputs and prefill
  replay reproduces the initial KV cache. Each decode step starts from the same boundary
  input and cache history, yielding the same states and cache updates.
As shown in Appendix~\ref{app:suffix-replay-exactness}, at every evaluation position $t$
  of calibration input $(d,i)$,
  \mbox{$\mathbf z_{S,d,i,t}^{\mathrm{Replay}}=\mathbf z_{S,d,i,t}^{\mathrm{Full}}$},
  preserving $\ell_{S,d,i}$ and $J_C(S)$ for the same reference $C$.

\subsection{Certified Candidate Comparison}
\label{sec:certified-candidate-evaluation}

Shared-prefix reuse reduces the cost per input, but computing a complete score still
  requires all calibration inputs. Determining whether a candidate can win may require only
  a subset. KVSteer derives a deterministic lower bound on $J_C(S)$ from partial observations
  to prune candidates that cannot outperform the incumbent.

\textbf{Objective lower bound.}
Since KL divergence is nonnegative, setting unobserved losses to zero gives a lower bound
  on $F(S)$.
The stratified SE in $J_C(S)$, however, can decrease as a loss increases.
Nonnegativity alone is therefore insufficient to bound the full score in this way.
Increasing any one loss in task $d$ by $\delta\geq 0$ increases $F(S)$ by
  $\delta/(Dn_d)$, and we show that the SE can decrease by at most this
  amount.
With the search center $C$ fixed within each round and $n_d\geq2$ for every task,
  $J_C(S)$ is thus nondecreasing in each input loss (Appendix~\ref{app:certified-lower-bounds}).
After $m$ input evaluations, KVSteer forms the vector $\boldsymbol{\ell}_S^{(m)}$ by
  retaining measured losses and zeroing unobserved entries.
By nonnegativity and monotonicity, evaluating the score on this vector gives a lower
  bound on the full score,
  \mbox{$B_{m,C}^*(S)=J_C(\boldsymbol{\ell}_S^{(m)})\leq J_C(S)$}.
Replacing zeros with measured losses tightens $B_{m,C}^*(S)$ monotonically to $J_C(S)$.

\textbf{Certified pruning.}
Let $J_{\mathrm{best},C}$ denote the lowest fully evaluated score in the current round. If
  $B_{m,C}^*(S)>J_{\mathrm{best},C}$, even zero remaining losses cannot beat the incumbent,
  so KVSteer stops evaluating the candidate.

\textbf{Input scheduling.}
Input order affects how quickly a candidate's lower bound crosses the pruning threshold.
  Each input's contribution depends on its unknown loss and the current observation vector
  $\boldsymbol{\ell}_S^{(m)}$. KVSteer estimates the increase by inserting the surrogate
  loss $\widetilde{\ell}_{S,u}$ into this vector.

It maximizes the estimated bound increase per unit cost,
\begingroup
\setlength{\abovedisplayskip}{5pt}
\setlength{\belowdisplayskip}{5pt}
\setlength{\abovedisplayshortskip}{4pt}
\setlength{\belowdisplayshortskip}{5pt}
\begin{equation}
u^*=\operatorname*{arg\,max}_{u\in\mathcal U_m}
  \frac{J_C\bigl(\boldsymbol{\ell}_S^{(m)}+\widetilde{\ell}_{S,u}\mathbf e_u\bigr)
  -B_{m,C}^*(S)}{c_u}.
\label{eq:adaptive-input-selection}
\end{equation}
\endgroup
Here $\mathcal U_m$ contains unevaluated inputs, $\mathbf e_u$ is the standard basis vector
  for $u$, and $c_u$ is its estimated cost.
The measured loss at $u^*$ updates the bound.
Surrogates guide scheduling, while measured losses certify pruning.


\subsection{Certified Search with Configuration-Conditioned~Feedback}
\label{sec:certified-search}

KVSteer uses the functional feedback collected during certified comparison to prioritize
  promising swaps and guide subsequent configuration updates.
  Appendix~\ref{app:algorithmic-details} provides the pseudocode and implementation details.

\textbf{Configuration-conditioned feedback.}
KVSteer starts at $S_0$ and generates candidates around the current search center $S$.
Each swap demotes one high-precision group and promotes one low-precision group,
  preserving the precision budget.
The resulting neighborhood is
\begingroup
\small
\setlength{\abovedisplayskip}{5pt}
\setlength{\belowdisplayskip}{5pt}
\setlength{\abovedisplayshortskip}{4pt}
\setlength{\belowdisplayshortskip}{5pt}
\begin{equation}
\mathcal N(S)=\{(S\setminus\{g^-\})\cup\{g^+\}\mid
  g^-\in S,\,g^+\in\mathcal G\setminus S\}.
\label{eq:swap-neighborhood}
\end{equation}
\endgroup
Each round considers $k(G-k)$ candidates. Nonadditive interactions prevent separate
  promotion and demotion estimates from reliably predicting a swap's joint effect. KVSteer
  therefore measures the functional response of the complete swap relative to the current
  center. For $S'\in\mathcal N(S)$ and calibration input $u$, this response is
  \mbox{$r_u(S'\mid S)=\ell_{S',u}-\ell_{S,u}$}. With the center's losses cached, each new
  observation immediately provides feedback for subsequent scheduling.

\textbf{Feedback-driven candidate scheduling.}
Input scheduling accelerates pruning by raising candidate lower bounds. Candidate scheduling
  can further accelerate pruning by finding better configurations early and lowering
  $J_{\mathrm{best},S}$. Since candidates differ in evaluation progress and task coverage,
  their partial observations are difficult to compare directly. KVSteer uses the current
  center's losses as a baseline and estimates task-specific loss shifts from observed swap
  responses.
Let $O_d(S')$ be the set of inputs in task $d$ already evaluated~for~$S'$.
The task-$d$ loss shift estimate is
\begingroup
\setlength{\abovedisplayskip}{5pt}
\setlength{\belowdisplayskip}{5pt}
\setlength{\abovedisplayshortskip}{4pt}
\setlength{\belowdisplayshortskip}{5pt}
\begin{equation}
\widehat{\delta}_d(S'\mid S)=
  \frac{\sum_{u\in O_d(S')}r_u(S'\mid S)}{\lvert O_d(S')\rvert+\rho}.
\label{eq:task-loss-shift}
\end{equation}
\endgroup
The shrinkage parameter $\rho>0$ limits overcorrection when few observations are
  available.
For each unevaluated input $u$ in task $d$, KVSteer adds the estimated shift to the
  center's measured loss and clips the result at zero to obtain the surrogate loss
  \mbox{$\widetilde{\ell}_{S',u}=\max(0,\ell_{S,u}+\widehat{\delta}_d(S'\mid S))$}.
KVSteer combines the measured and surrogate losses into a complete loss vector and
  applies $J_S$ to predict the candidate's score.
A candidate with no observations receives the initial prediction $J_S(S)=F(S)$.

The same surrogate losses guide candidate and input scheduling. After probing across tasks,
  KVSteer selects the active candidate with the lowest predicted score and its next input
  via Equation~\eqref{eq:adaptive-input-selection}. Each measured loss updates the predicted
  score and lower bound. Whenever a fully evaluated candidate improves
  $J_{\mathrm{best},S}$, KVSteer rechecks all remaining candidates for pruning.

\textbf{Certified configuration updates.}
After certifying the comparisons in the current neighborhood, KVSteer moves to the
  lowest-scoring candidate if its score under the current center is below $F(S)$, then
  rebuilds the neighborhood.
When a candidate reappears, KVSteer reuses its measured losses and updates its functional
  responses, predicted score, and lower bound relative to the new center without additional inference.
KVSteer stops when complete scores and certified lower bounds rule out every improvement
  in the current neighborhood.
Every accepted swap satisfies $J_C(S)<F(C)$. Since the SE penalty is
  nonnegative, each update strictly decreases $F(S)$. The feasible set is finite.
Under exact comparisons, the search thus terminates at $S^\star$ satisfying
  \mbox{$J_{S^\star}(S^\star)\leq J_{S^\star}(S'),\ \forall S'\in\mathcal N(S^\star)$}
  (Appendix~\ref{app:search-local-optimality}).

\section{Experiments}
We evaluate functional fidelity, precision allocation, and search efficiency.

\definecolor{evaluationboxbg}{HTML}{FAF4DF}
\definecolor{evaluationboxtitle}{HTML}{F2E8CC}
\definecolor{evaluationboxborder}{HTML}{CDBB8D}
\begin{tcolorbox}[
  colback=evaluationboxbg,
  colframe=evaluationboxborder,
  colbacktitle=evaluationboxtitle,
  coltitle=black,
  fonttitle=\normalfont\normalsize,
  title={\raisebox{-0.4em}{\includegraphics[height=1.8em]{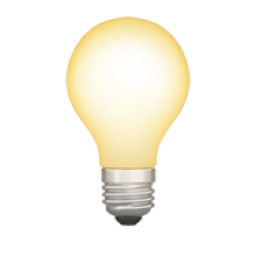}}%
    \hspace{0.35em}Research Questions},
  boxrule=0.5pt,
  arc=2pt,
  left=4pt,right=4pt,top=3pt,bottom=3pt,
  before skip=3pt,after skip=3pt,boxsep=1.5pt
]
\raggedright
\textbf{RQ1 (Functional performance):} How well does KVSteer preserve functional fidelity
  and downstream performance under a fixed KV-cache budget?
\par
\textbf{RQ2 (Function-driven configuration selection):} Does end-to-end evaluation improve
  precision allocation? Does optimizing complete configurations yield further gains?
\par
\textbf{RQ3 (Certified search efficiency):} Can KVSteer reduce search cost while preserving
  the correctness of evaluations and configuration comparisons?
\end{tcolorbox}

\begin{figure*}[!t]
\captionsetup{justification=raggedright,singlelinecheck=false,skip=4pt}
\centering
\begin{minipage}[t]{0.32\textwidth}
\centering
\includegraphics[width=\linewidth]{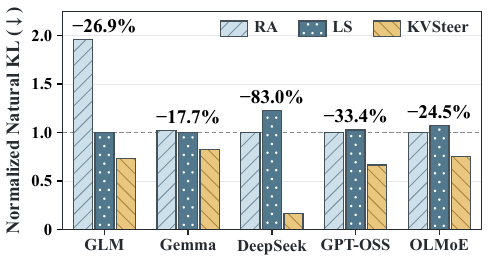}
\caption{Natural KL normalized to the better of RA and LS.}
\label{fig:cross-model-kl}
\end{minipage}\hfill%
\begin{minipage}[t]{0.32\textwidth}
\centering
\includegraphics[width=\linewidth]{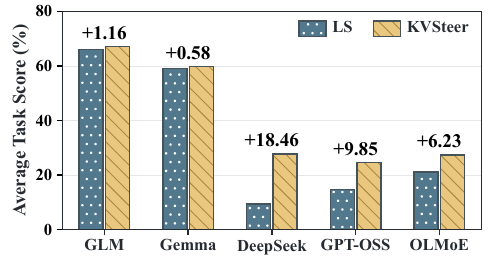}
\caption{Cross-model task scores and gains over LS (pp).}
\label{fig:cross-model-downstream}
\end{minipage}\hfill%
\begin{minipage}[t]{0.32\textwidth}
\centering
\includegraphics[width=\linewidth]{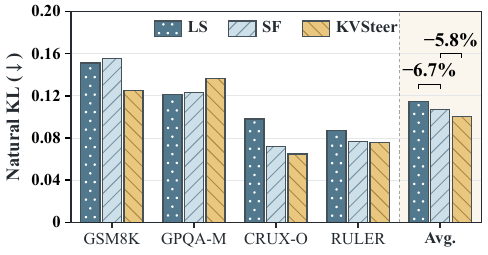}
\caption{Natural KL on Qwen3-30B-A3B at 6 bits.}
\label{fig:rq2-functional-optimization}
\end{minipage}
\end{figure*}

\subsection{Experimental Setup}
\label{sec:experimental-setup}

\paragraph{Datasets.}
We use GSM8K~\citep{cobbe2021training} for math reasoning,
  GPQA-Main (GPQA-M)~\citep{rein2024gpqa} for scientific reasoning,
  CRUXEval-O (CRUX-O)~\citep{gu2024cruxeval} for code reasoning, and
  RULER~\citep{hsieh2024ruler} for long-context retrieval and comprehension.

\textbf{Models and Quantization Settings.} Following Section~\ref{sec:routing-effects}, we evaluate Qwen3-30B-A3B-Instruct-2507-FP8
  using 12 layer groups and Q4/Q8 KV-cache quantization. Assigning Q8 to 3, 6, or 9 groups
  yields nominal average bit widths of 5, 6, and 7 bits, respectively. We test five more
  sparse MoE models near 6~bits (Appendix~\ref{app:cross-model-evaluation}).

\textbf{Baselines.} Uniform Q4 and Uniform Q8 serve as fixed-precision references.
Our controls are random allocation (RA) and allocation by local sensitivity (LS).

\begingroup
\setlength{\intextsep}{5pt}
\begin{table}[H]
\captionsetup{skip=4pt}
\centering
\caption{Downstream task scores (\%) on Qwen3-30B-A3B in the shared Q4/Q8 configuration space.}
\label{tab:qwen_common_downstream_bits}
\begingroup
\fontsize{8.5}{11.5}\selectfont
\setlength{\tabcolsep}{1.6pt}
\renewcommand{\arraystretch}{1.15}
\begin{tabularx}{\columnwidth}{@{}cl*{5}{>{\centering\arraybackslash}X}@{}}
\toprule
\textbf{Bits} & \textbf{Method} & \textbf{GSM8K} & \textbf{GPQA-M} &
\textbf{CRUX-O} & \textbf{RULER} & \textbf{Avg.} \\
\midrule
5 & KVTuner & 75.00 & 42.00 & 55.00 & 92.85 & 66.21 \\
  & KVmix & 63.00 & 33.00 & 30.00 & 66.55 & 48.14 \\
  & PM-KVQ & 75.00 & 48.00 & 53.00 & 85.85 & 65.46 \\
  & AutoQuant KV & 77.00 & 43.00 & 58.00 & 84.73 & 65.68 \\
  & \textcolor[HTML]{236589}{\textbf{KVSteer}} & 79.00 & 47.00 & 57.00 & 88.45 &
    \textcolor[HTML]{236589}{\textbf{67.86}} \\
\midrule
6 & KVTuner & 78.00 & 50.00 & 55.00 & 80.90 & 65.97 \\
  & KVmix & 78.00 & 37.00 & 39.00 & 79.70 & 58.42 \\
  & PM-KVQ & 77.00 & 46.00 & 56.00 & 91.99 & 67.75 \\
  & AutoQuant KV & 78.00 & 44.00 & 60.00 & 89.65 & 67.91 \\
  & \textcolor[HTML]{236589}{\textbf{KVSteer}} & 78.00 & 45.00 & 60.00 & 89.95 &
    \textcolor[HTML]{236589}{\textbf{68.24}} \\
\midrule
7 & KVTuner & 84.00 & 47.00 & 57.00 & 89.97 & 69.49 \\
  & KVmix & 83.00 & 46.00 & 59.00 & 93.91 & 70.48 \\
  & PM-KVQ & 83.00 & 47.00 & 59.00 & 92.78 & 70.44 \\
  & AutoQuant KV & 77.00 & 45.00 & 62.00 & 92.53 & 69.13 \\
  & \textcolor[HTML]{236589}{\textbf{KVSteer}} & 82.00 & 48.00 & 63.00 & 91.99 &
    \textcolor[HTML]{236589}{\textbf{71.25}} \\
\bottomrule
\end{tabularx}
\endgroup
\end{table}
\endgroup

KVTuner~\citep{li2025kvtuner}, KVmix~\citep{li2026kvmix}, PM-KVQ~\citep{liu2026pmkvq}, and NVIDIA AutoQuant~KV~\citep{nvidia2026autoquantkv}
  represent mixed-precision methods
  from academia and industry.

\subsection{End-to-End Functional Performance (RQ1)}
\label{sec:end-to-end-functional-performance}

\textbf{Functional Fidelity.} KVSteer's fidelity advantage is clearest at the tightest
  precision budget (Figures~\ref{fig:qwen-common-kl-bits} and~\ref{fig:qwen-macro-kl-bits}).
  At 5~bits, it reduces macro-average natural KL by 7.2\% over the strongest baseline.

\textbf{Downstream Task Performance.} KVSteer achieves the highest macro-average task
  score at all three budgets, exceeding the strongest baseline by 1.65, 0.33, and 0.77
  percentage points, respectively (Table~\ref{tab:qwen_common_downstream_bits}).
  These gains support using output fidelity to preserve task performance.

\textbf{Cross-Model Performance.} LS yields higher natural KL than RA on three of five
  additional models, showing that LS varies in effectiveness across models
  (Figure~\ref{fig:cross-model-kl}). By evaluating complete configurations, KVSteer lowers
  natural KL versus both baselines on all five models, by 37.12\% on average versus each
  model's stronger baseline. It also exceeds LS on all five in task score, by 7.26
  percentage points on average (Figure~\ref{fig:cross-model-downstream}, Appendix~\ref{app:cross-model-evaluation}).

\textbf{Across Precision Pairs.} Functional feedback guides each choice. KVSteer lowers
  macro-average natural KL versus RA at Q2/Q4, Q2/Q8, and Q4/Q16. Gains peak at Q2/Q8:
  75.4\% lower KL and a 16.13-point gain in macro-average task score versus LS
  (Appendix~\ref{app:precision-pairs}).

\begingroup
\setlength{\intextsep}{6pt}
\begin{table}[!t]
\centering
\captionsetup{skip=4pt}
\caption{Overall search efficiency.}
\label{tab:overall-search-efficiency}
\setlength{\tabcolsep}{2pt}
\renewcommand{\arraystretch}{1.06}
\begin{tabular*}{\columnwidth}{@{\extracolsep{\fill}}lrrrr@{}}
\toprule
\textbf{Method} & \textbf{Full} & \textbf{Inputs} & \textbf{Time (h)} & \textbf{Speedup} \\
\midrule
Full Evaluation & 109 & 3488 & 4.93 & 1.00$\times$ \\
+ Prefix Reuse & 109 & 3488 & 3.91 & 1.26$\times$ \\
+ Certified Elimination & 4 & 2153 & 1.89 & 2.60$\times$ \\
+ Adaptive Scheduling & 4 & 1855 & 1.81 & 2.72$\times$ \\
\textbf{KVSteer} & \textbf{4} & \textbf{1489} & \textbf{1.49} & \textbf{3.31}$\times$ \\
\bottomrule
\end{tabular*}
\end{table}
\endgroup

\subsection{Effectiveness of Configuration-Level Functional Optimization (RQ2)}
\label{sec:function-guided-allocation}

To examine functional evaluation and group interactions, we introduce Static Functional
  (SF). SF allocates precision by individual promotion gains, leaving interactions among
  jointly promoted groups out of the ranking.

\textbf{Effect of Functional Evaluation.} Replacing the LS criterion with end-to-end
  gains reduces macro-average natural KL by 6.66\%
  (Figure~\ref{fig:rq2-functional-optimization}). SF raises KL on GSM8K and GPQA-M,
  illustrating how better valuation can improve average fidelity while static rankings
  still misestimate the gains of joint configurations.

\textbf{Effect of Configuration-Level Optimization.} Joint search with Paired-SE
  reduces macro-average natural KL by a further 5.82\% versus SF. KVSteer reverses
  SF's degradation on GSM8K, lowering KL by 19.71\% versus SF. It achieves the lowest
  KL on three of four tasks and lowers macro-average natural KL by 12.10\% versus LS.
  Functional evaluation thus guides both group valuation and complete configuration
  optimization (Appendix~\ref{app:configuration-functional-optimization}).

\textbf{Cross-Task Generalization.} Across four leave-one-task-out folds on a fixed
  configuration pool, functional valuation raises mean rank correlation with held-out KL
  from 0.810 to 0.887 and reduces mean held-out natural KL by 3.99\% versus LS
  (Appendix~\ref{app:configuration-functional-optimization}).

\begingroup
\setlength{\intextsep}{5pt}
\captionsetup{hypcap=false,justification=raggedright,singlelinecheck=false,skip=4pt}
\begin{figure}[!t]
\centering
\begin{minipage}[t]{0.49\columnwidth}
\centering
\includegraphics[width=\linewidth]{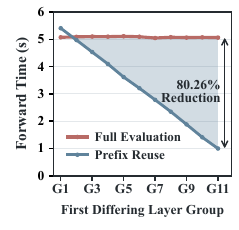}
\caption{Forward time by first differing group.}
\label{fig:prefix-reuse-forward-time}
\end{minipage}\hfill%
\begin{minipage}[t]{0.49\columnwidth}
\centering
\includegraphics[width=\linewidth]{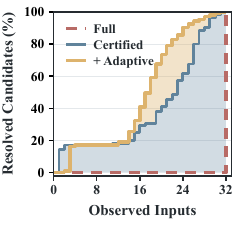}
\caption{Resolution of matched eliminations.}
\label{fig:certified-evaluation-effectiveness}
\end{minipage}\par\vspace{-14pt}
\end{figure}
\endgroup

\subsection{Certified Search Efficiency (RQ3)}
\label{sec:certified-search-efficiency}

\textbf{Overall Search Efficiency.} At the same evaluation count, prefix reuse reduces
  forward time by 20.66\% (Table~\ref{tab:overall-search-efficiency}). Certified pruning
  saves the most computation, cutting full configuration evaluations from 109 to 4.
  Adaptive scheduling and cross-round loss reuse further cut measured observations.
  KVSteer uses 42.69\% of the input evaluations for the same search path and final
  configuration, speeding up forward computation by $3.31\times$.

\textbf{Effectiveness of Certified Evaluation.} Across 105 pruning decisions, fixed-order
  certification requires 19.29 of 32 inputs on average to rule out a candidate
  (Figure~\ref{fig:certified-evaluation-effectiveness}). Scheduling by observed feedback
  reduces that count to 16.45 (14.7\%). Both strategies prune correctly.

\textbf{Efficiency and Exactness of Prefix Reuse.} Savings grow with the shared prefix.
  At the first precision difference in G11, skipping 40 layers saves 80.26\% of forward
  time (Figure~\ref{fig:prefix-reuse-forward-time}). Replay matches full execution in logits,
  functional losses, and verified expert selections (Appendix~\ref{app:prefix-reuse-exactness-rq3}).
  Prefix reuse stays exact when suffix routing changes.

\section{Conclusion}
In sparse MoE models, local KV recovery can diverge from end-to-end functional gains,
  and each layer group's gain depends on the precision configuration. These findings
  motivate a shift from valuing layer groups independently by sensitivity to optimizing
  complete precision configurations. \mbox{KVSteer} uses feedback under natural execution
  to guide cross-layer allocation. Shared-prefix reuse and certified comparison deliver
  a $3.31\times$ forward-pass speedup with the same search path and final configuration.
  Across six sparse MoE models, configuration-level optimization helps preserve model
  function under tight KV-cache budgets.


\section*{AI Disclosure Statement}

Generative AI tools were used to assist with methodological discussions, mathematical
derivations, experimental implementation and analysis, and manuscript preparation.
All reported experimental results were verified against actual execution records, and
all mathematical arguments were reviewed by the authors. The authors take full
responsibility for the content of this work.

\section*{Impact Statement}

This work aims to improve the resource efficiency of sparse MoE inference through
configuration-level KV-cache precision allocation. Preserving model functionality under
limited memory budgets may facilitate the deployment of large language models on
resource-constrained hardware.

\brokenpenalty=\savedbrokenpenalty
\bibliography{references}
\bibliographystyle{icml2027}

\clearpage
\onecolumn
\appendix
\raggedbottom
\patchcmd{\section}{\large\bf}{\large\bf\color{citationblue}}{}{}
\captionsetup[table]{labelfont={bf,color=citationblue},skip=5pt}
\captionsetup[figure]{labelfont={bf,color=citationblue},format=hang,skip=5pt}
\captionsetup[subfigure]{labelfont={bf,color=citationblue},format=plain,skip=3pt}
\newcommand{\apphighlight}[1]{\textcolor{citationblue}{\textbf{#1}}}
\setlength{\heavyrulewidth}{0.7pt}
\setlength{\lightrulewidth}{0.4pt}
\setlength{\intextsep}{8pt plus 2pt minus 2pt}
\setlength{\textfloatsep}{10pt plus 2pt minus 2pt}

\newcommand{\appentry}[2]{%
  \noindent\hyperref[#1]{%
    \makebox[1.8em][l]{\bfseries\ref*{#1}.}%
    \textcolor{black}{#2}\nobreak\hspace{0.6em}%
    \textcolor{citationblue!45}{\dotfill}%
    \hspace{0.6em}\textbf{\pageref*{#1}}}\par
}
\begin{tcolorbox}[
  title={Appendix Contents\hfill\small Page},
  fonttitle=\normalsize\bfseries,coltitle=citationblue!85!black,
  colbacktitle=citationblue!10,colback=citationblue!3,
  colframe=citationblue!40,boxrule=0.5pt,arc=2pt,
  boxsep=0pt,left=10pt,right=10pt,toptitle=4pt,bottomtitle=4pt,
  top=5pt,bottom=5pt,before skip=0pt,after skip=5pt
]
\setlength{\parskip}{0pt}
\appentry{app:full-rankings}{Local and Functional Rankings}
\appentry{app:routing-effects}{Routing Amplification and Erosion}
\appentry{app:configuration-dependent-benefits}{Configuration-Dependent Functional Gains}
\appentry{app:mathematical-analysis}{Mathematical Analysis of Functional Responses}
\appentry{app:theoretical-guarantees}{Theoretical Guarantees}
\appentry{app:algorithmic-details}{Algorithmic Details}
\appentry{app:supplementary-experiments}{Supplementary Experimental Results}
\end{tcolorbox}

\section{Local and Functional Rankings}
\label{app:full-rankings}
We report the complete rankings of the 12 KV layer groups of
  Qwen3-30B-A3B-Instruct-2507-FP8 on all four datasets.
Prefill and Decode rank groups by the mean reduction in KV reconstruction mean squared
  error (MSE), while
  Functional ranks them by the mean functional gain, measured as the reduction in output
  KL divergence under natural execution.
Rank 1 denotes the highest upgrade priority.
\begin{table}[H]
\centering
\caption{Complete layer-group rankings under the three criteria.}
\label{tab:ranking-full}
\renewcommand{\arraystretch}{1.02}
\vspace{5pt}
\newenvironment{rankingpanel}[1]{%
  \begin{minipage}[t]{0.48\linewidth}\centering\normalsize
  \apphighlight{#1}\par\vspace{5pt}%
  \begin{tabular*}{\linewidth}{@{\extracolsep{\fill}\hspace{5pt}}cccc@{\hspace{5pt}}}
  \toprule
  \textbf{Rank} & \textbf{Prefill} & \textbf{Decode} & \textbf{Functional} \\
  \midrule
}{%
  \bottomrule
  \end{tabular*}\end{minipage}%
}
\begin{rankingpanel}{GSM8K}
1 & \textbf{G1} & \textbf{G1} & \textbf{G1} \\
2 & \textbf{G3} & \textbf{G3} & \textbf{G6} \\
3 & \textbf{G2} & \textbf{G6} & \textbf{G4} \\
\midrule
4 & G6 & G2 & G9 \\
5 & G9 & G9 & G8 \\
6 & G4 & G4 & G12 \\
7 & G5 & G5 & G5 \\
8 & G8 & G8 & G10 \\
9 & G10 & G10 & G3 \\
10 & G7 & G7 & G7 \\
11 & G11 & G11 & G2 \\
12 & G12 & G12 & G11 \\
\end{rankingpanel}
\hfill
\begin{rankingpanel}{GPQA-M}
1 & \textbf{G1} & \textbf{G1} & \textbf{G1} \\
2 & \textbf{G3} & \textbf{G3} & \textbf{G3} \\
3 & \textbf{G2} & \textbf{G2} & \textbf{G4} \\
\midrule
4 & G6 & G6 & G2 \\
5 & G9 & G9 & G5 \\
6 & G4 & G4 & G9 \\
7 & G5 & G5 & G12 \\
8 & G8 & G8 & G6 \\
9 & G10 & G10 & G7 \\
10 & G7 & G7 & G8 \\
11 & G11 & G11 & G10 \\
12 & G12 & G12 & G11 \\
\end{rankingpanel}
\par\vspace{12pt}
\begin{rankingpanel}{CRUX-O}
1 & \textbf{G1} & \textbf{G1} & \textbf{G1} \\
2 & \textbf{G3} & \textbf{G3} & \textbf{G4} \\
3 & \textbf{G2} & \textbf{G2} & \textbf{G10} \\
\midrule
4 & G6 & G6 & G12 \\
5 & G9 & G9 & G9 \\
6 & G4 & G4 & G3 \\
7 & G5 & G5 & G7 \\
8 & G8 & G8 & G11 \\
9 & G10 & G10 & G8 \\
10 & G7 & G7 & G6 \\
11 & G11 & G11 & G5 \\
12 & G12 & G12 & G2 \\
\end{rankingpanel}
\hfill
\begin{rankingpanel}{RULER}
1 & \textbf{G1} & \textbf{G1} & \textbf{G1} \\
2 & \textbf{G3} & \textbf{G3} & \textbf{G3} \\
3 & \textbf{G2} & \textbf{G2} & \textbf{G6} \\
\midrule
4 & G6 & G9 & G5 \\
5 & G9 & G6 & G2 \\
6 & G4 & G4 & G8 \\
7 & G5 & G5 & G9 \\
8 & G8 & G8 & G7 \\
9 & G10 & G10 & G4 \\
10 & G7 & G7 & G10 \\
11 & G11 & G11 & G11 \\
12 & G12 & G12 & G12 \\
\end{rankingpanel}
\end{table}
G1 is consistently ranked first across all datasets, while the remaining groups exhibit
  varying degrees of disagreement between local and functional rankings.
\clearpage
\subsection{Agreement Between Rankings}
We further quantify ranking agreement using Spearman's $\rho$ over all 12 groups and
  Top-$k$ overlap among the highest-priority groups.
Top-$k$ overlap reports the number of shared groups among the top-$k$ positions, shown as
  shared groups/$k$.
\begin{table}[H]
\centering\normalsize
\renewcommand{\arraystretch}{1.18}
\caption{Pairwise agreement between ranking criteria.}
\label{tab:ranking-agreement}
\begin{tabular*}{\textwidth}{@{\extracolsep{\fill}}llccc@{}}
\toprule
\textbf{Dataset} & \textbf{Views} & \textbf{Spearman $\rho$} & \textbf{Top-3 overlap} & \textbf{Top-4 overlap} \\
\midrule
\textbf{GSM8K} & Prefill / Decode & 0.993 & 2/3 & 4/4 \\
 & Prefill / Functional & 0.392 & 1/3 & 2/4 \\
 & Decode / Functional & 0.455 & 2/3 & 2/4 \\
\midrule[0.25pt]
\textbf{GPQA-M} & Prefill / Decode & 1.000 & 3/3 & 4/4 \\
 & Prefill / Functional & 0.769 & 2/3 & 3/4 \\
 & Decode / Functional & 0.769 & 2/3 & 3/4 \\
\midrule[0.25pt]
\textbf{CRUX-O} & Prefill / Decode & 1.000 & 3/3 & 4/4 \\
 & Prefill / Functional & 0.007 & 1/3 & 1/4 \\
 & Decode / Functional & 0.007 & 1/3 & 1/4 \\
\midrule[0.25pt]
\textbf{RULER} & Prefill / Decode & 0.993 & 3/3 & 3/4 \\
 & Prefill / Functional & 0.874 & 2/3 & 3/4 \\
 & Decode / Functional & 0.846 & 2/3 & 2/4 \\
\bottomrule
\end{tabular*}
\end{table}
The two local rankings remain highly consistent across datasets.
Their agreement with the functional ranking is more task-dependent, with the largest
  discrepancies observed on GSM8K and CRUX-O.

\subsection{Local and Functional Rankings across Models}
\label{app:cross-model-rankings}
We repeat the comparison in Section~\ref{sec:ranking-comparison} on GLM-4.7-Flash, Gemma 4
  26B-A4B-it, and GPT-OSS-20B using the same 32 GSM8K inputs.
Each model uses its own fixed all-Q4 token trajectories and layer groups, as defined in
  Appendix~\ref{app:cross-model-routing}.
Prefill and Decode rank groups by the mean reduction in KV reconstruction MSE; Functional
  ranks them by the mean functional gain, measured as the output KL reduction relative to
  the unquantized-KV reference under natural execution.
Local MSE reductions are averaged equally over keys, values, and layers within each group,
  then over inputs.
All comparisons are within each model.

\begin{table}[H]
\centering\normalsize
\caption{Top-3 layer groups on GSM8K across additional models.}
\label{tab:cross-model-ranking-top3}
\renewcommand{\arraystretch}{1.18}
\begin{tabular*}{\textwidth}{@{\extracolsep{\fill}}lll@{}}
\toprule
\textbf{Model} & \textbf{Criterion} & \textbf{Top-3 groups} \\
\midrule
\textbf{GLM-4.7-Flash} & Prefill & $G6 \rightarrow G7 \rightarrow G8$ \\
 & Decode & $G7 \rightarrow G9 \rightarrow G8$ \\
 & Functional & $G2 \rightarrow G1 \rightarrow G5$ \\
\midrule[0.25pt]
\textbf{Gemma 4 26B-A4B-it} & Prefill & $G14 \rightarrow G13 \rightarrow G10$ \\
 & Decode & $G9 \rightarrow G15 \rightarrow G13$ \\
 & Functional & $G10 \rightarrow G8 \rightarrow G9$ \\
\midrule[0.25pt]
\textbf{GPT-OSS-20B} & Prefill & $G2 \rightarrow G22 \rightarrow G1$ \\
 & Decode & $G22 \rightarrow G2 \rightarrow G20$ \\
 & Functional & $G2 \rightarrow G12 \rightarrow G4$ \\
\bottomrule
\end{tabular*}
\end{table}
The highest-priority groups differ across criteria in all three models.
For example, Gemma's G14 and G13 rank first and second under Prefill but last two under
  Functional; GPT-OSS's G22 ranks first under Decode but \mbox{nineteenth under Functional}.

\begin{table}[H]
\centering\normalsize
\caption{Ranking agreement on GSM8K across additional models.}
\label{tab:cross-model-ranking-agreement}
\renewcommand{\arraystretch}{1.18}
\begin{tabular*}{\textwidth}{@{\extracolsep{\fill}}llccc@{}}
\toprule
\textbf{Model} & \textbf{Views} & \textbf{Spearman $\rho$} & \textbf{Top-3 overlap} & \textbf{Top-4 overlap} \\
\midrule
\textbf{GLM-4.7-Flash} & Prefill / Decode & 0.900 & 2/3 & 4/4 \\
 & Prefill / Functional & -0.409 & 0/3 & 1/4 \\
 & Decode / Functional & -0.409 & 0/3 & 1/4 \\
\midrule[0.25pt]
\textbf{Gemma 4 26B-A4B-it} & Prefill / Decode & 0.886 & 1/3 & 3/4 \\
 & Prefill / Functional & -0.007 & 1/3 & 2/4 \\
 & Decode / Functional & 0.157 & 1/3 & 1/4 \\
\midrule[0.25pt]
\textbf{GPT-OSS-20B} & Prefill / Decode & 0.971 & 2/3 & 3/4 \\
 & Prefill / Functional & 0.292 & 1/3 & 1/4 \\
 & Decode / Functional & 0.322 & 1/3 & 2/4 \\
\bottomrule
\end{tabular*}
\end{table}
Spearman's $\rho$ uses all groups in each model (11 for GLM, 15 for Gemma, and 24 for
  GPT-OSS); Top-$k$ overlap is shown as shared groups/$k$.
The two local rankings are highly correlated, whereas their agreement with the functional
  ranking is substantially lower in every model.
Thus, the discrepancy between local and functional upgrade priorities also occurs beyond
  Qwen.

\section{Routing Amplification and Erosion}
\label{app:routing-effects}

\subsection{Across Datasets}
\label{app:additional-routing-effects}
\begin{figure}[H]
  \centering
  \begin{subfigure}[t]{0.325\textwidth}
    \centering
    \includegraphics[width=\linewidth]{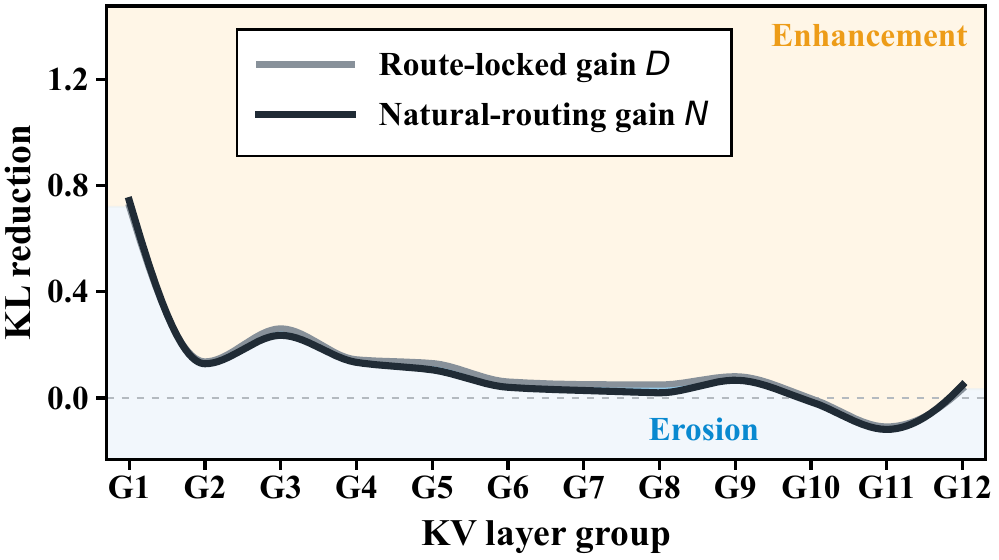}
    \caption{GPQA-M}
    \label{fig:route-effect-gpqa}
  \end{subfigure}\hfill
  \begin{subfigure}[t]{0.325\textwidth}
    \centering
    \includegraphics[width=\linewidth]{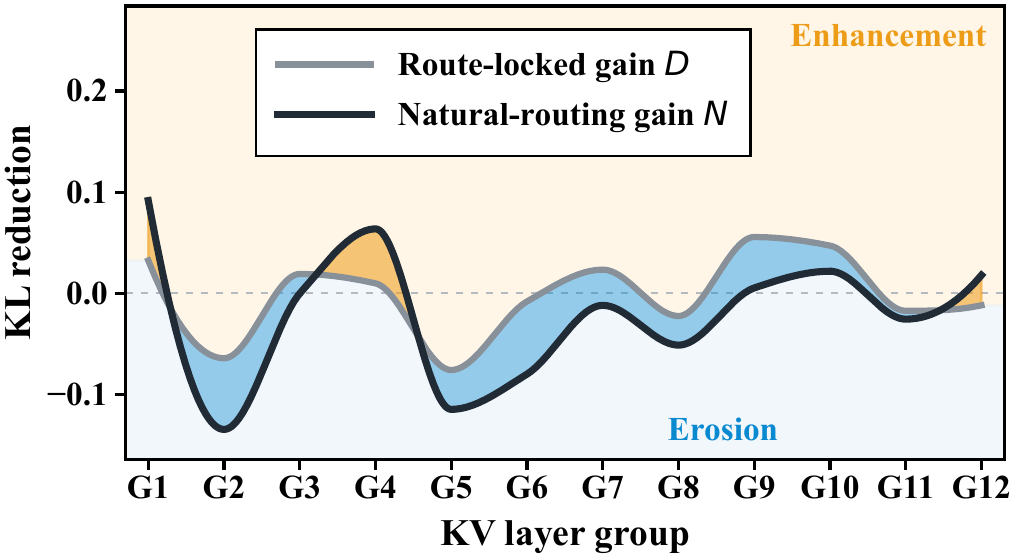}
    \caption{CRUX-O}
    \label{fig:route-effect-crux}
  \end{subfigure}\hfill
  \begin{subfigure}[t]{0.325\textwidth}
    \centering
    \includegraphics[width=\linewidth]{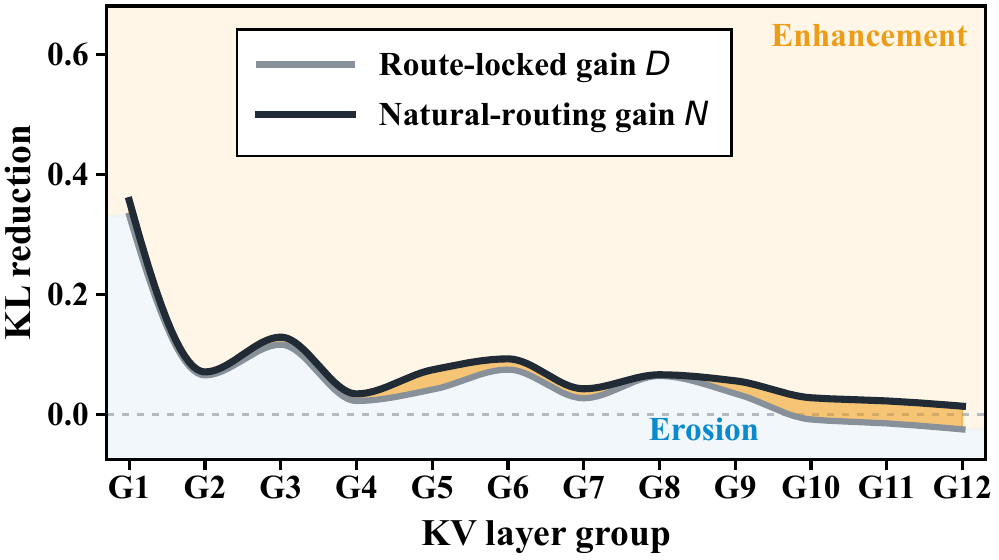}
    \caption{RULER}
    \label{fig:route-effect-ruler}
  \end{subfigure}
  \caption{Routing amplification and erosion on additional datasets.
Results are averaged over 32 inputs per dataset; vertical scales differ across panels.}
  \label{fig:additional-routing-effects}
\end{figure}

We extend the analysis in Figure~\ref{fig:routing-mediated-profile} to GPQA-M,
  CRUX-O, and RULER under the same protocol.
As shown in Figure~\ref{fig:additional-routing-effects}, the routing effect varies across
  tasks.
GPQA-M and CRUX-O exhibit both amplification and erosion across layer groups,
  whereas all 12 groups on RULER have positive mean routing effects.
These results show that routing amplification and erosion are not specific to GSM8K, and
  their direction and magnitude vary across tasks.

\subsubsection{Measurement Details}
\label{app:measurement-scope}
The reference uses the same FP8 weight checkpoint with unquantized KV caches.
KL is computed in the direction $\mathrm{KL}(\mathrm{reference}\Vert\mathrm{candidate})$,
  averaged over prediction positions and then over inputs.
Natural and Route-lock executions use the same fixed all-Q4 token trajectory and the same
  KV precision configuration.
Natural allows expert selections to follow the current hidden states, whereas Route-lock
  reuses the expert selections of the all-Q4 baseline during decode and retains natural
  routing during prefill.
Under this Route-lock intervention, the projection of router logits also changes mixture
  weights.
Accordingly, $M=N-D$ measures the functional gain difference between Natural and
  Route-lock and should not be interpreted as an isolated causal effect of expert
  identity.

The 1,024-token prompt limit truncates one GPQA-M input, including its final text and
  assistant generation marker.
Excluding this input changes each group mean $M$ by less than 0.0022 and preserves all
  signs.

\subsection{Across Models}
\label{app:cross-model-routing}
We further examine whether routing amplification and erosion are specific to the Qwen
  model used in the main experiments.
We evaluate GLM-4.7-Flash, Gemma 4 26B-A4B-it, and GPT-OSS-20B on the same 32 GSM8K
  inputs, using model-specific all-Q4 trajectories of up to 24 tokens and unquantized KV
  outputs as references.
For each model, we upgrade one KV layer group from Q4 to Q8 and compare its functional
  gain under Route-lock and Natural.
Because the models differ in architecture, group size, and KV cost, we compare $D$ and $N$
  only within each model.

For GLM, we hold layers 12, 24, and 36 at Q4 and partition the remaining layers in depth
  order into 11 four-layer groups (one-based indexing).
Gemma uses 15 adjacent two-layer groups, and GPT-OSS uses 24 single-layer groups.
\begin{figure}[H]
  \centering
  \begin{subfigure}[t]{0.325\textwidth}
    \centering
    \includegraphics[width=\linewidth]{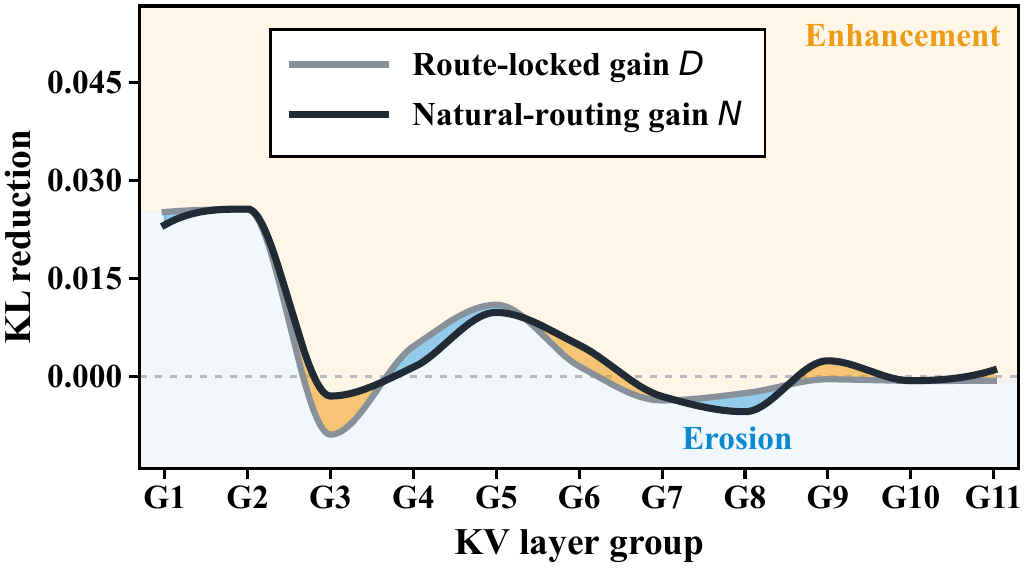}
    \caption{GLM-4.7-Flash}
    \label{fig:routing-glm}
  \end{subfigure}\hfill
  \begin{subfigure}[t]{0.325\textwidth}
    \centering
    \includegraphics[width=\linewidth]{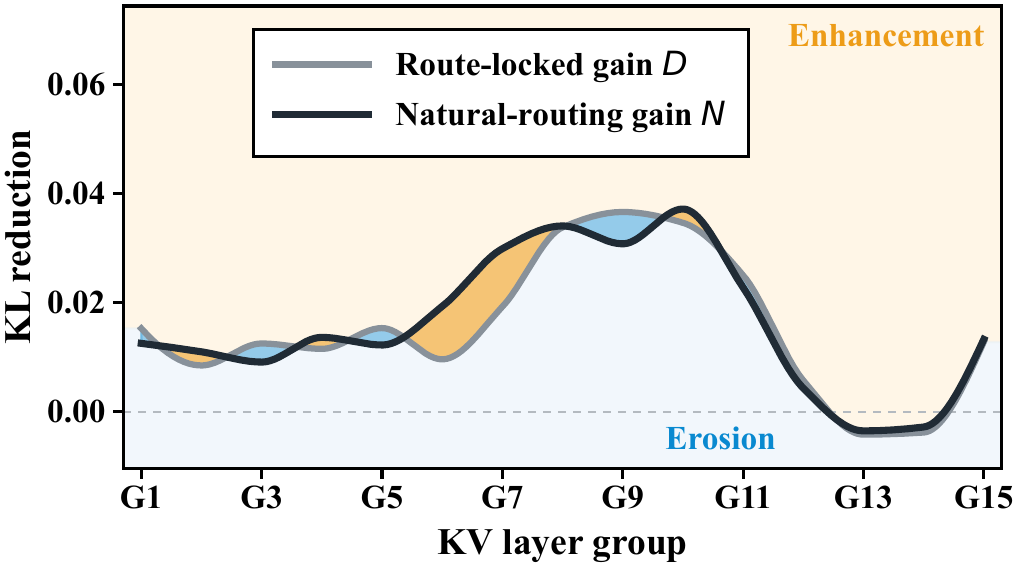}
    \caption{Gemma 4 26B-A4B-it}
    \label{fig:routing-gemma}
  \end{subfigure}
  \hfill
  \begin{subfigure}[t]{0.325\textwidth}
    \centering
    \includegraphics[width=\linewidth]{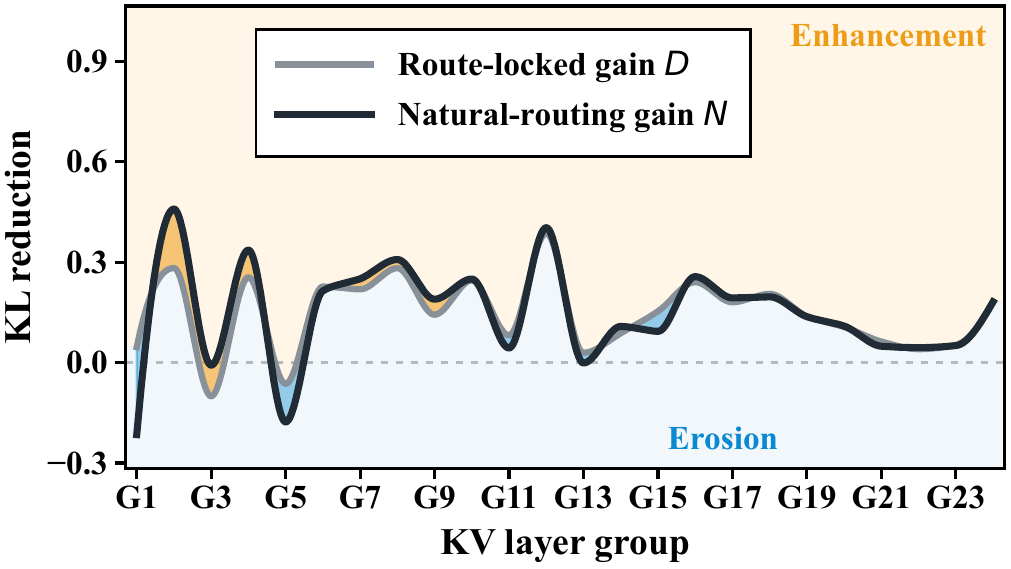}
    \caption{GPT-OSS-20B}
    \label{fig:routing-gpt}
  \end{subfigure}
  \caption{Routing amplification and erosion across additional MoE models on GSM8K.
Results are averaged over 32 inputs per model; vertical scales differ across panels.}
  \label{fig:cross-model-routing}
\end{figure}
All three models exhibit both positive and negative mean routing effects across layer
  groups, showing that the observed amplification and erosion are not unique to the Qwen
  model used in the main analysis.
\section{Configuration-Dependent Functional Gains}
\label{app:configuration-dependent-benefits}

\subsection{Two Background Configurations across Datasets}
\label{app:two-background-gains}
We apply the protocol in Section~\ref{sec:configuration-dependence} to GPQA-M,
  CRUX-O, and RULER, using 32 inputs per dataset and the same backgrounds
  $C_A=\{G1,G4,G6\}$ and $C_B=\{G1,G2,G3\}$.
\begin{figure}[H]
\centering
\begin{subfigure}[t]{0.325\textwidth}\centering
\includegraphics[width=\linewidth]{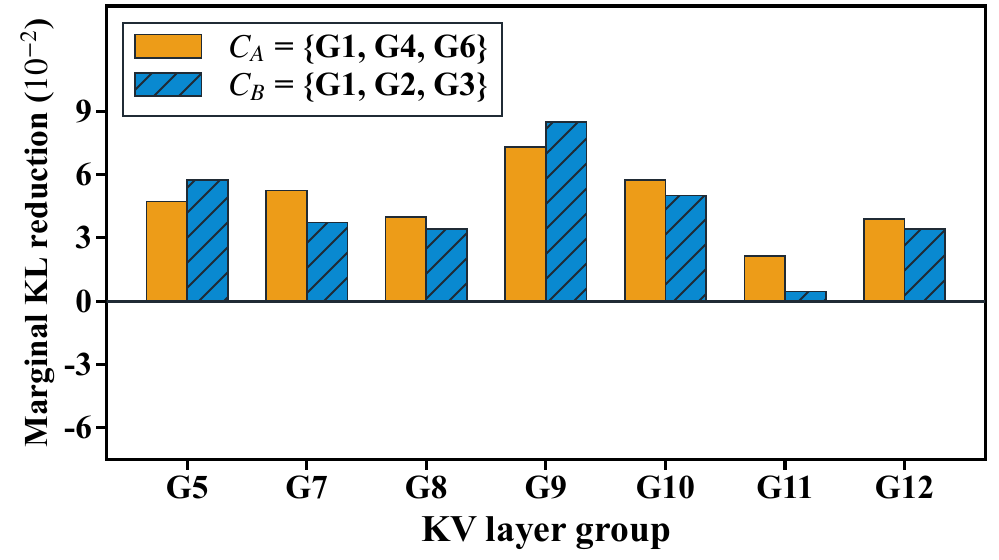}
\caption{GPQA-M}\end{subfigure}
\hfill
\begin{subfigure}[t]{0.325\textwidth}\centering
\includegraphics[width=\linewidth]{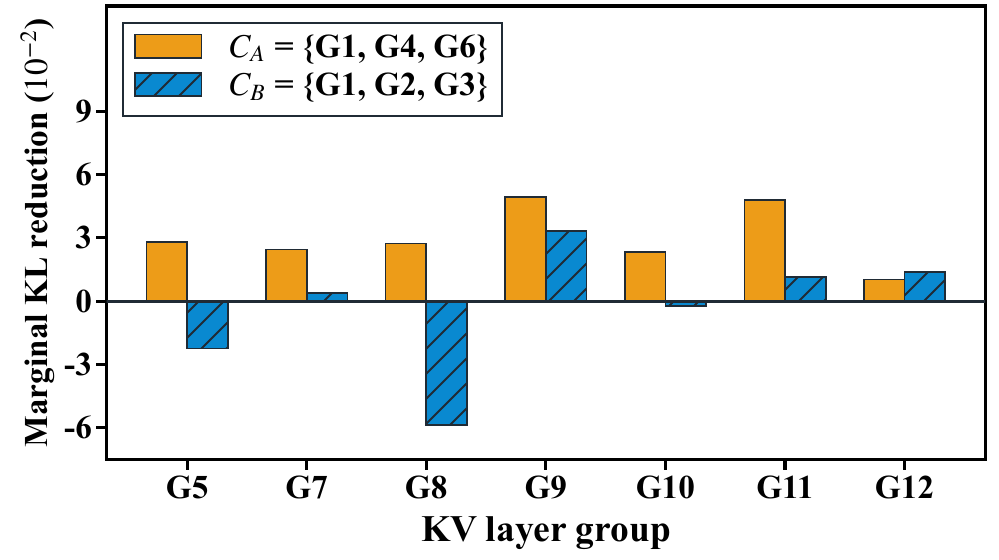}
\caption{CRUX-O}\end{subfigure}
\hfill
\begin{subfigure}[t]{0.325\textwidth}\centering
\includegraphics[width=\linewidth]{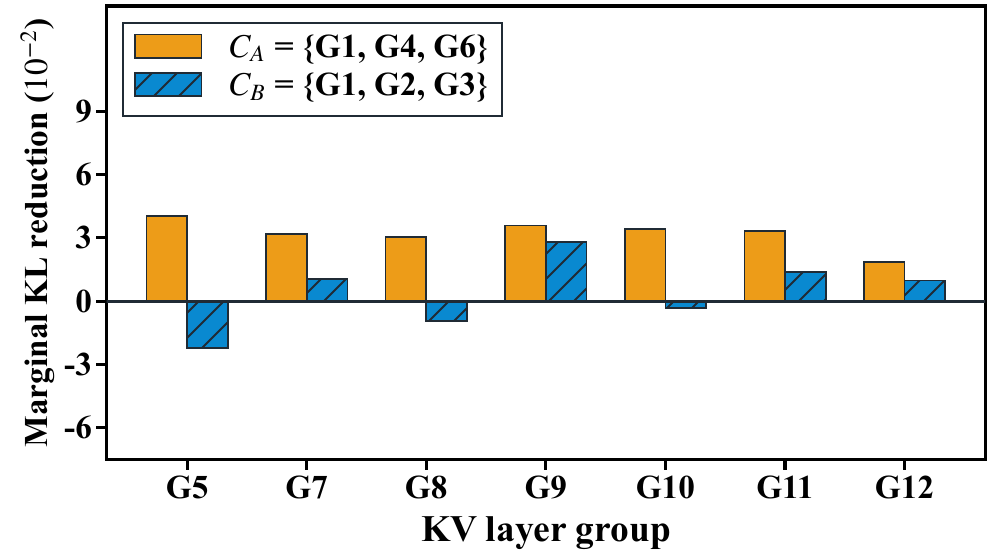}
\caption{RULER}\end{subfigure}
\caption{Mean marginal KL reductions under two equal-budget backgrounds.
Orange solid bars represent $C_A$ and blue hatched bars represent $C_B$.
All panels use the same vertical scale.}
\label{fig:additional-context-gains}
\end{figure}
Mean functional gains differ between backgrounds, with sign changes observed on CRUX-O
  and RULER.
GPQA-M retains positive mean functional gains for all seven candidate groups.
These plots show sample means rather than tests of statistical significance.

\subsection{Across Models}
\label{app:cross-model-context}
We repeat the comparison in Section~\ref{sec:configuration-dependence} on GLM-4.7-Flash,
  Gemma 4 26B-A4B-it, and GPT-OSS-20B using the same 32 GSM8K inputs and each model's
  fixed all-Q4 token trajectories.
For each model, we fix $C_A=\{G1,G4,G6\}$ and $C_B=\{G1,G2,G3\}$ before measuring
  configuration-dependent functional gains, and upgrade every group that remains at Q4 in
  both backgrounds.
Group definitions follow Appendix~\ref{app:cross-model-routing}.
The two backgrounds have equal KV precision budgets within each model; for Gemma, both
  contain two sliding-attention pairs and one mixed-attention pair.
\begin{figure}[H]
\centering
\begin{subfigure}[t]{0.325\textwidth}\centering
\includegraphics[width=\linewidth]{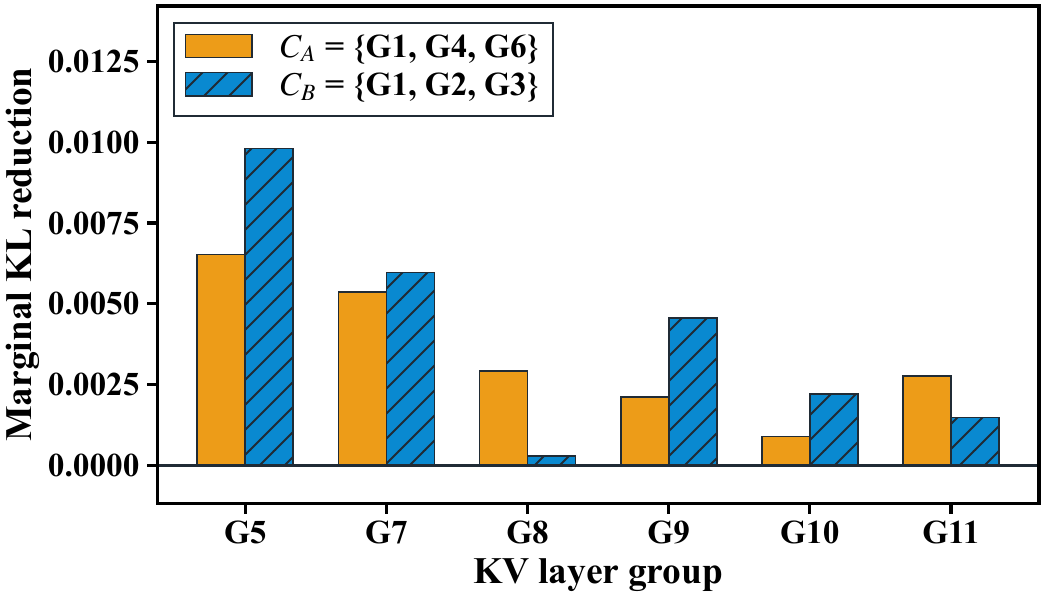}
\caption{GLM-4.7-Flash}\end{subfigure}\hfill
\begin{subfigure}[t]{0.325\textwidth}\centering
\includegraphics[width=\linewidth]{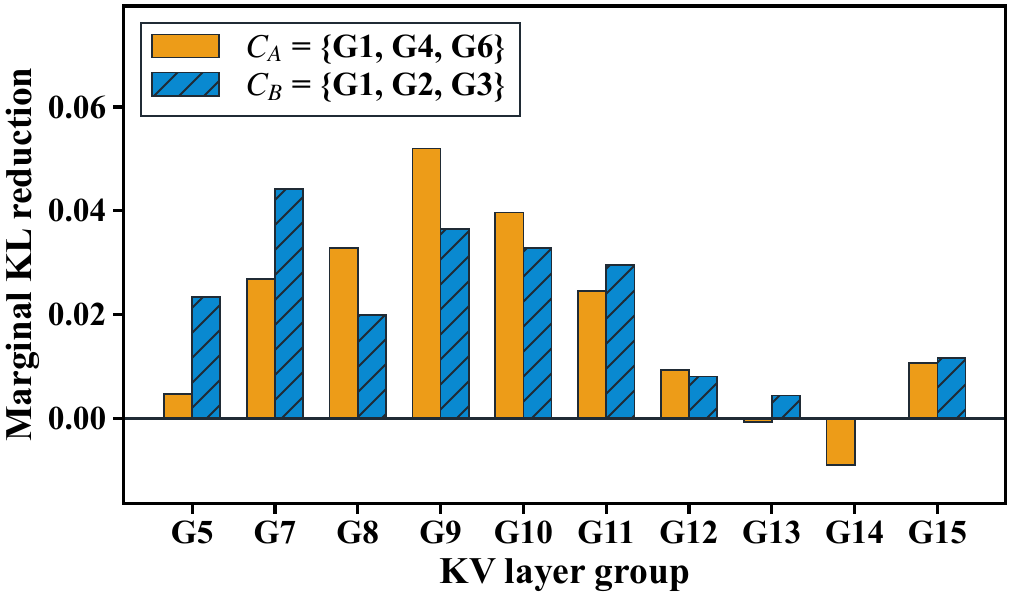}
\caption{Gemma 4 26B-A4B-it}\end{subfigure}\hfill
\begin{subfigure}[t]{0.325\textwidth}\centering
\includegraphics[width=\linewidth]{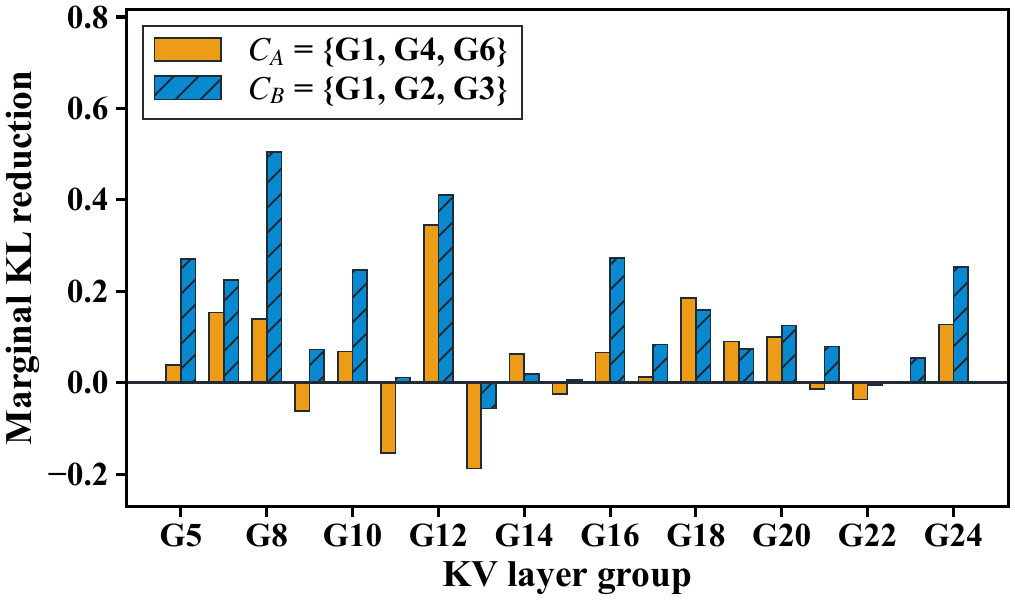}
\caption{GPT-OSS-20B}\end{subfigure}
\caption{Configuration-dependent functional gains across additional MoE models on GSM8K
  (32 inputs per model).
Orange solid bars show $C_A$ and blue hatched bars show $C_B$; vertical scales differ
  across panels.}
\label{fig:cross-model-context}
\end{figure}
Mean functional gains vary between backgrounds in all three models.
The corresponding ranking correlations are $\rho=0.486$, $0.806$, and $0.779$ for GLM,
  Gemma, and GPT-OSS, respectively.
GLM retains positive mean functional gains for all six candidates, while Gemma and GPT-OSS
  exhibit mean sign changes for one and four groups, respectively.

\subsection{Conditional Functional Gains}
\label{app:configuration-coverage}
This complements the two three-group Q8 backgrounds in
  Section~\ref{sec:configuration-dependence} with single-group Q8 backgrounds.
We upgrade target group $i$ to Q8 with group $j$ already at Q8 and all other groups at Q4.
Comparisons use natural execution and identical inputs and fixed all-Q4 token
  trajectories.
Each conditional functional gain averages 32 inputs.
The 66 unordered pairs yield 132 directed gains, with 11 backgrounds per target.
A sign change denotes opposite signs of mean functional gains across backgrounds, not
  statistical significance.
\begin{table}[H]
\centering\normalsize
\renewcommand{\arraystretch}{1.15}
\caption{Groups whose mean functional gain changes sign across the 11 contexts.
Each dataset shown uses all 66 pairs and 32 inputs.}
\label{tab:configuration-coverage}
\begin{tabularx}{\linewidth}{@{}p{0.26\linewidth}X@{}}
\toprule
\textbf{Dataset} & \textbf{Groups with functional gains of opposite signs across contexts} \\
\midrule
\textbf{GSM8K} & G2, G3, G5, G7, G10, G11 \\
\textbf{GPQA-M} & G4, G7, G8, G10, G11 \\
\textbf{CRUX-O} & G2--G12 \\
\textbf{RULER} & G4, G8 \\
\bottomrule
\end{tabularx}
\end{table}
The functional gain of the same layer group varies with the precision configurations of
  other layer groups and can even reverse sign.
This shows that layer-group promotion gains are not independent, and a fixed upgrade
  priority obtained under a single background configuration cannot readily reflect the
  group's actual functional value under other configurations.

\section{Mathematical Analysis of Functional Responses}
\label{app:mathematical-analysis}
\setcounter{equation}{0}
\renewcommand{\theequation}{\thesection.\arabic{equation}}
\renewcommand{\theHequation}{appendix.\thesection.\arabic{equation}}

\begingroup
\setlength{\parskip}{4pt}
\subsection{Exact Decomposition of Functional Responses}
\label{app:exact-functional-response}

For a fixed input and evaluation position along a fixed token trajectory, let $p^\star$ be
  the unquantized-KV reference distribution.
Under natural execution, configuration $S$ produces logits $\mathbf z_S$ and distribution
  $p_S=\operatorname{softmax}(\mathbf z_S)$.
Promoting a layer group $g\notin S$ changes the logits by $\delta\mathbf z_g(S)=\mathbf
  z_{S\cup\{g\}}-\mathbf z_S$.
Write $A(\mathbf z)=\log\sum_j e^{z_j}$ and $\ell(\mathbf
  z)=D_{\mathrm{KL}}(p^\star\Vert\operatorname{softmax}(\mathbf z))$.
The softmax definition gives
\begin{equation}
\ell(\mathbf z)=\sum_j p_j^\star\log p_j^\star-(p^\star)^\top\mathbf z+A(\mathbf z).
\label{eq:app-logit-loss}
\end{equation}
For any finite logits $\mathbf z$ and shift $\mathbf v$, let
  $p=\operatorname{softmax}(\mathbf z)$ and $p'=\operatorname{softmax}(\mathbf z+\mathbf
  v)$.
Then
\begin{align}
\ell(\mathbf z)-\ell(\mathbf z+\mathbf v)
&=(p^\star)^\top\mathbf v-\bigl[A(\mathbf z+\mathbf v)-A(\mathbf z)\bigr],\notag\\
D_{\mathrm{KL}}(p\Vert p')
&=-p^\top\mathbf v+A(\mathbf z+\mathbf v)-A(\mathbf z).
\label{eq:app-softmax-loss-differences}
\end{align}
Eliminating the log-sum-exp difference yields the identity
\begin{equation}
\ell(\mathbf z)-\ell(\mathbf z+\mathbf v)
=(p^\star-p)^\top\mathbf v-D_{\mathrm{KL}}(p\Vert p').
\label{eq:app-output-response-identity}
\end{equation}
Substituting $\mathbf z=\mathbf z_S$ and $\mathbf v=\delta\mathbf z_g(S)$ proves
  Equation~\eqref{eq:functional-response}:
\begin{equation}
\delta_g^{\mathrm{func}}(S)
=\underbrace{(p^\star-p_S)^\top\delta\mathbf z_g(S)}_{\text{correction alignment}}
-\underbrace{D_{\mathrm{KL}}(p_S\Vert p_{S\cup\{g\}})}_{\text{curvature penalty}}.
\label{eq:app-exact-functional-decomposition}
\end{equation}
This identity does not assume a small logit shift or unchanged expert selections.

To obtain the integral form of the curvature penalty, differentiate $A$:
\begin{equation}
\nabla A(\mathbf z)=p(\mathbf z),\qquad
\nabla^2 A(\mathbf z)=F(\mathbf z)=\operatorname{diag}(p(\mathbf z))-p(\mathbf z)p(\mathbf
  z)^\top.
\label{eq:app-kl-derivatives}
\end{equation}
For $p_t=\operatorname{softmax}(\mathbf z_S+t\delta\mathbf z_g(S))$ and
  $F_t=\operatorname{diag}(p_t)-p_tp_t^\top$, Taylor's formula with integral remainder
  gives
\begin{equation}
\begin{aligned}
D_{\mathrm{KL}}(p_S\Vert p_{S\cup\{g\}})
&=A(\mathbf z_S+\delta\mathbf z_g(S))-A(\mathbf z_S)-p_S^\top\delta\mathbf z_g(S)\\
&=\int_0^1(1-t)\delta\mathbf z_g(S)^\top F_t\delta\mathbf z_g(S)\,\mathrm dt.
\end{aligned}
\label{eq:app-logsumexp-integral}
\end{equation}
The first equality follows from Equation~\eqref{eq:app-softmax-loss-differences}.
Moreover, for any vector $\mathbf v$,
\begin{equation}
\mathbf v^\top F_t\mathbf v
=\sum_j p_{t,j}v_j^2-\left(\sum_j p_{t,j}v_j\right)^2
=\operatorname{Var}_{j\sim p_t}(v_j)\geq0.
\label{eq:app-curvature-psd}
\end{equation}
Thus, $F_t$ is positive semidefinite and the curvature penalty is nonnegative.
A promotion reduces KL loss exactly when its correction alignment exceeds this penalty.

For evaluation averages, let $u$ index the fixed input--position pairs, with weights
  $w_u\geq0$ and $\sum_u w_u=1$, and write $\langle x\rangle_w=\sum_u w_u x_u$.
Using the same reference distributions, positions, and weights for every configuration,
  define $\mathcal L(S)=\langle D_{\mathrm{KL}}(p^\star\Vert p_S)\rangle_w$ and
  $\Delta_g(S)=\langle\delta_g^{\mathrm{func}}(S)\rangle_w=\mathcal L(S)-\mathcal
  L(S\cup\{g\})$.
Below, input and position indices are suppressed inside $\langle\cdot\rangle_w$.
\subsection{Local Recovery and Conditional Execution}
\label{app:local-functional-analysis}

\subsubsection{Local KV Recovery}

Starting from the all-Q4 configuration, consider promoting the KV cache of layer group $g$
  to Q8.
Let $\mathbf K_g^\star$ denote the group's reference KV, and let $\mathbf K_g^{(4)}$ and
  $\mathbf K_g^{(8)}$ be reconstructions of this same reference at Q4 and Q8.
Flatten and concatenate the key and value tensors into vectors of dimension $d_g$.
Define $\mathbf e_g^{(4)}=\mathbf K_g^\star-\mathbf K_g^{(4)}$, $\mathbf e_g^{(8)}=\mathbf
  K_g^\star-\mathbf K_g^{(8)}$, and $\delta\mathbf K_g=\mathbf K_g^{(8)}-\mathbf
  K_g^{(4)}=\mathbf e_g^{(4)}-\mathbf e_g^{(8)}$.
The reduction in KV reconstruction MSE is
\begin{equation}
\Delta_g^{\mathrm{local}}
=\frac{\|\mathbf e_g^{(4)}\|_2^2-\|\mathbf e_g^{(8)}\|_2^2}{d_g}
=\frac{2\langle\mathbf e_g^{(4)},\delta\mathbf K_g\rangle-\|\delta\mathbf K_g\|_2^2}{d_g}.
\label{eq:app-local-recovery}
\end{equation}

Let $f_g$ map the group's KV values to the output logits, with other boundary inputs
  fixed.
Write $\delta\mathbf z_g=\delta\mathbf z_g(\varnothing)$ and $p_4=p_{\varnothing}$.
A local expansion is valid only where $f_g$ is twice continuously differentiable, expert
  selections remain unchanged, and $\delta\mathbf K_g$ consistently represents the KV
  perturbation in this mapping.
Under these conditions,
\begin{equation}
\delta\mathbf z_g=J_g\delta\mathbf K_g+O(\|\delta\mathbf K_g\|_2^2),
\qquad
J_g=\left.\frac{\partial f_g}{\partial\mathbf K_g}\right|_{\mathbf K_g^{(4)}}.
\label{eq:app-kv-jacobian}
\end{equation}
Applying Equation~\eqref{eq:app-output-response-identity} at the all-Q4 logits, with
  distribution $p_4$, gives the first-order functional response
\begin{equation}
\delta_g^{\mathrm{func}}(\varnothing)
=(p^\star-p_4)^\top J_g\delta\mathbf K_g+O(\|\delta\mathbf K_g\|_2^2).
\label{eq:app-functional-jacobian}
\end{equation}
Local KV recovery depends on the reconstruction error and its change, whereas functional
  gain additionally depends on the propagation Jacobian and alignment with the output
  residual.
Consequently, larger local recovery need not imply larger functional gain or a higher
  functional ranking.

The Jacobian approximation need not hold across discrete routing boundaries.
Reconstructions of a fixed reference KV also need not capture the full difference between
  natural executions, since promotion can change inputs and actual KV values in later
  layers within the group.
These restrictions apply to Equation~\eqref{eq:app-kv-jacobian}, while the output-level
  identity in Appendix~\ref{app:exact-functional-response} remains exact.

\subsubsection{Routing Amplification and Erosion}
\label{app:routing-functional-analysis}

For the same configuration $S$ and fixed token trajectory, let $\mathbf z_N$ and $\mathbf
  z_D$ be the logits under Natural and Route-lock, respectively.
Natural selects experts from the current hidden states; Route-lock reuses the all-Q4
  expert selections during decode and retains natural routing during prefill, as specified
  in Appendix~\ref{app:measurement-scope}.
Set $\mathbf r=\mathbf z_N-\mathbf z_D$, $p_N=\operatorname{softmax}(\mathbf z_N)$, and
  $p_D=\operatorname{softmax}(\mathbf z_D)$.
With the same all-Q4 loss as the baseline for both functional gains, their difference is
  $M(S)=N(S)-D(S)=\langle\ell(\mathbf z_D)-\ell(\mathbf z_N)\rangle_w$.
Applying Equation~\eqref{eq:app-output-response-identity} with $\mathbf z=\mathbf z_D$ and
  $\mathbf v=\mathbf r$ gives
\begin{equation}
M(S)=\left\langle(p^\star-p_D)^\top\mathbf r-D_{\mathrm{KL}}(p_D\Vert p_N)\right\rangle_w.
\label{eq:app-route-exact-kl}
\end{equation}
Hence, $M(S)>0$ exactly when the mean correction alignment exceeds the mean curvature
  penalty, and $M(S)<0$ when it falls below that penalty.
The routing-related output response can therefore amplify or erode functional gain,
  depending on its direction relative to the Route-lock residual and its curvature cost.
This comparison concerns the specified intervention and does not isolate a causal effect
  of expert identity.
\subsection{Nonadditive Functional Interactions}
\label{app:configuration-interaction-analysis}

\subsubsection{Decomposition of Functional Interactions}

For distinct unpromoted groups $g,h\notin S$, define
  $I_{g,h}(S)=\Delta_g(S\cup\{h\})-\Delta_g(S)$.
Substituting the definition of $\Delta_g$ gives
\begin{equation}
I_{g,h}(S)=\mathcal L(S\cup\{g\})+\mathcal L(S\cup\{h\})-\mathcal L(S)-\mathcal
  L(S\cup\{g,h\}).
\label{eq:app-discrete-interaction}
\end{equation}
A positive interaction increases the gain of promoting $g$ after $h$ is promoted; a
  negative interaction decreases it.
The expression is symmetric in $g$ and $h$.

At each evaluation position, write $\mathbf z=\mathbf z_S$, $\mathbf z_g=\mathbf
  z_{S\cup\{g\}}$, $\mathbf z_h=\mathbf z_{S\cup\{h\}}$, and $\mathbf z_{gh}=\mathbf
  z_{S\cup\{g,h\}}$.
Define the individual shifts $\mathbf a=\mathbf z_g-\mathbf z$ and $\mathbf b=\mathbf
  z_h-\mathbf z$ and the joint-output nonadditivity $\mathbf c=\mathbf z_{gh}-\mathbf
  z_g-\mathbf z_h+\mathbf z$, so that $\mathbf z_{gh}=\mathbf z+\mathbf a+\mathbf
  b+\mathbf c$.
Adding and subtracting $\ell(\mathbf z+\mathbf a+\mathbf b)$ inside the evaluation average
  separates the interaction into
\begin{equation}
\begin{aligned}
I_{g,h}(S)&=I_{g,h}^{\mathrm{geom}}(S)+I_{g,h}^{\mathrm{nonadd}}(S),\\
I_{g,h}^{\mathrm{geom}}(S)
&=\left\langle\ell(\mathbf z+\mathbf a)+\ell(\mathbf z+\mathbf b)-\ell(\mathbf
  z)-\ell(\mathbf z+\mathbf a+\mathbf b)\right\rangle_w,\\
I_{g,h}^{\mathrm{nonadd}}(S)
&=\left\langle\ell(\mathbf z+\mathbf a+\mathbf b)-\ell(\mathbf z+\mathbf a+\mathbf
  b+\mathbf c)\right\rangle_w.
\end{aligned}
\label{eq:app-interaction-sum}
\end{equation}

\paragraph{KL cross-curvature.}
For a fixed evaluation position, let $H(s,t)=\ell(\mathbf z+s\mathbf a+t\mathbf b)$ on
  $[0,1]^2$.
Since $\nabla^2\ell=\nabla^2 A=F$, the chain rule gives $\partial^2H/(\partial t\,\partial
  s)=\mathbf a^\top F_{s,t}\mathbf b$, where $p_{s,t}=\operatorname{softmax}(\mathbf
  z+s\mathbf a+t\mathbf b)$ and $F_{s,t}=\operatorname{diag}(p_{s,t})-p_{s,t}p_{s,t}%
  ^\top$.
Integrating twice yields
\begin{equation}
\int_0^1\int_0^1\mathbf a^\top F_{s,t}\mathbf b\,\mathrm dt\,\mathrm ds
=H(1,1)-H(1,0)-H(0,1)+H(0,0).
\label{eq:app-cross-curvature-proof}
\end{equation}
Therefore,
\begin{equation}
I_{g,h}^{\mathrm{geom}}(S)
=-\left\langle\int_0^1\int_0^1\mathbf a^\top F_{s,t}\mathbf b\,\mathrm dt\,\mathrm
  ds\right\rangle_w.
\label{eq:app-geometric-integral}
\end{equation}
The integrand is $\mathbf a^\top F_{s,t}\mathbf b=\operatorname{Cov}_{j\sim
  p_{s,t}}(a_j,b_j)$ and can have either sign.
Thus, even additive logit shifts ($\mathbf c=\mathbf0$) need not give additive functional
  gains.

\paragraph{Joint-output nonadditivity.}
Let $\mathbf z_{ab}=\mathbf z+\mathbf a+\mathbf b$, $p_{ab}=\operatorname{softmax}(\mathbf
  z_{ab})$, and $p_{gh}=\operatorname{softmax}(\mathbf z_{ab}+\mathbf c)$.
Applying Equation~\eqref{eq:app-output-response-identity} to $\mathbf z_{ab}$ and $\mathbf
  c$ gives
\begin{equation}
I_{g,h}^{\mathrm{nonadd}}(S)
=\left\langle(p^\star-p_{ab})^\top\mathbf c-D_{\mathrm{KL}}(p_{ab}\Vert
  p_{gh})\right\rangle_w.
\label{eq:app-nonadditive-contribution}
\end{equation}
This term measures the functional contribution of the difference between the actual joint
  response and the sum of individual responses.
Combining the two components gives the exact identity
\begin{equation}
I_{g,h}(S)=\left\langle-\int_0^1\int_0^1\mathbf a^\top F_{s,t}\mathbf b\,\mathrm
  dt\,\mathrm ds+(p^\star-p_{ab})^\top\mathbf c-D_{\mathrm{KL}}(p_{ab}\Vert
  p_{gh})\right\rangle_w.
\label{eq:app-exact-interaction}
\end{equation}
For one evaluation position, the averaging brackets can be omitted.
For multiple positions and inputs, this identity follows by linearity of the fixed
  weighted average; it does not apply KL to an averaged output distribution.

\subsubsection{Implications for Precision Allocation}
\label{app:interaction-implications}

Suppose $I_{g,h}(S)=0$ for every distinct pair $g,h$ and every background excluding both
  groups.
This condition is over the full subset space $2^{\mathcal G}$, including intermediate
  configurations, rather than only one fixed-budget slice.
For any $S=\{h_1,\ldots,h_m\}$ excluding $g$, add its groups one at a time.
Since $\Delta_g(T\cup\{h\})=\Delta_g(T)$ at each step,
  $\Delta_g(S)=\Delta_g(\varnothing)$.
Summing the gains as the groups in $S$ are promoted sequentially gives
\begin{equation}
\mathcal L(S)=\mathcal L(\varnothing)-\sum_{g\in S}\Delta_g(\varnothing).
\label{eq:app-additive-loss}
\end{equation}
Conversely, this representation implies $\Delta_g(S)=\Delta_g(\varnothing)$ and hence
  $I_{g,h}(S)=0$ for every admissible $g,h,S$.
Thus, loss decomposes into independent group contributions if and only if all such
  interactions vanish.

Differences between backgrounds can be expressed by accumulating interactions along a
  configuration path.
For $C_A=\{G1,G4,G6\}$ and $C_B=\{G1,G2,G3\}$, remove G4 and G6, then add G2 and G3.
For any target $g\notin C_A\cup C_B$, the interaction definition gives
\begin{equation}
\Delta_g(C_B)-\Delta_g(C_A)=-I_{g,G4}(\{G1,G6\})-I_{g,G6}(\{G1\})+I_{g,G2}(\{G1\})+I_{g,%
  G3}(\{G1,G2\}).
\label{eq:app-background-telescoping}
\end{equation}
The intermediate configurations need not preserve the precision budget, since this is an
  algebraic identity.
For G11, the mean gains in Section~\ref{sec:configuration-dependence} give
  $\Delta_{G11}(C_B)-\Delta_{G11}(C_A)=-0.0246-0.0335=-0.0581$, so at least one
  interaction on this path is nonzero.
These conclusions hold for the evaluation averages because discrete differences commute
  with the fixed weighted sum.

A nonzero interaction establishes configuration dependence, although it alone need not
  produce a ranking change or sign reversal.
The ranking changes and sign reversals observed in
  Section~\ref{sec:configuration-dependence} show that fixed promotion priorities do not
  capture the gains in both backgrounds.
When interactions are present, the functional loss of a complete precision configuration
  cannot be recovered by summing fixed independent group gains.
\par
\endgroup

\section{Theoretical Guarantees}
\label{app:theoretical-guarantees}
\setcounter{equation}{0}

\begingroup
\setlength{\parskip}{4pt}
\setlength{\abovedisplayskip}{8pt plus 2pt minus 2pt}
\setlength{\belowdisplayskip}{8pt plus 2pt minus 2pt}
\subsection{Exactness of Suffix Replay}
\label{app:suffix-replay-exactness}

Let $S_0$ be the initial configuration and $S\neq S_0$ the candidate to evaluate, with
  first precision difference $b=\min\{l\mid q_l(S)\neq q_l(S_0)\}$.
Fix the model parameters and token trajectory, and assume deterministic execution with the
  same per-layer numerical operations, position indices, masks, and cache conventions in
  both execution modes.
For every layer $l<b$, the two configurations use the same KV-cache precision.
Induction over layers and token positions therefore gives identical attention
  computations, expert selections, and cache updates in this prefix.
In particular, the inputs to layer $b$ satisfy
\begin{equation}
\mathbf h_{b,t}^{S}=\mathbf h_{b,t}^{S_0},\qquad\forall t.
\label{eq:app-prefix-boundary-equality}
\end{equation}

Replay loads these boundary inputs and the associated auxiliary state, then re-executes
  prefill from layer $b$ using configuration $S$.
Full execution and replay consequently construct the same suffix KV-cache, including its
  quantization state.
Writing $\mathcal K_{S,t}$ for the suffix cache after decode step $t$, with $t=0$ denoting
  the end of prefill, gives
\begin{equation}
\mathcal K_{S,0}^{\mathrm{Replay}}=\mathcal K_{S,0}^{\mathrm{Full}}.
\label{eq:app-replay-prefill-cache}
\end{equation}
Suppose the caches agree after step $t-1$.
At step $t$, the same boundary inputs, precision configuration, and previous suffix cache
  produce identical hidden states, expert routing, and cache updates, so
\begin{equation}
\mathcal K_{S,t}^{\mathrm{Replay}}=\mathcal K_{S,t}^{\mathrm{Full}},\qquad
\mathbf z_{S,t}^{\mathrm{Replay}}=\mathbf z_{S,t}^{\mathrm{Full}}.
\label{eq:app-replay-induction}
\end{equation}
Induction proves equality at every decode step; the same argument gives equality at
  evaluated prefill positions.
Thus, suffix replay preserves the output distributions, input-level losses $\ell_{S,d,i}$,
  and configuration score $J_C(S)$ at the same reference $C$, proving replay equivalence in
  Section~\ref{sec:exact-functional-evaluation} under the stated execution assumptions.

\pagebreak
\subsection{Validity of Certified Lower Bounds}
\label{app:certified-lower-bounds}

View Equation~\eqref{eq:configuration-score} as a function of the calibration loss vector:
  $J_C(\boldsymbol\ell)=F(\boldsymbol\ell)+\operatorname{SE}_C(\boldsymbol\ell)$.
The center $C$ is fixed within each round, and each task has $n_d\geq2$ inputs.

\paragraph{Coordinatewise monotonicity.}
Let $\mathbf g_d=\boldsymbol\ell_{C,d}-\boldsymbol\ell_d$ be the paired-gain
  vector in task $d$, and let $P_d=I-\mathbf1\mathbf1^\top/n_d$ be its centering matrix.
Since the sample variance is $s_d^2=\|P_d\mathbf g_d\|_2^2/(n_d-1)$, the stratified
  SE is
\begin{equation}
\operatorname{SE}_C(\boldsymbol\ell)=\frac{1}{D}\sqrt{\sum_{d=1}^{D}\frac{\|P_d\mathbf
  g_d\|_2^2}{n_d(n_d-1)}}.
\label{eq:app-se-centered-norm}
\end{equation}
Increase the loss of input $u=(d,i)$ by $\delta\geq0$, where $\mathbf e_u$ is the
  corresponding unit vector in the complete loss vector.
The task-balanced mean increases by
\begin{equation}
F(\boldsymbol\ell+\delta\mathbf e_u)-F(\boldsymbol\ell)=\frac{\delta}{Dn_d}.
\label{eq:app-mean-coordinate-increment}
\end{equation}
The paired-gain vector for task $d$ changes to $\mathbf g_d-\delta\mathbf e_i$.
Equation~\eqref{eq:app-se-centered-norm} is the Euclidean norm of the concatenated vectors
  $P_d\mathbf g_d/\sqrt{n_d(n_d-1)}$, divided by $D$.
The reverse triangle inequality therefore gives
\begin{equation}
\left|\operatorname{SE}_C(\boldsymbol\ell+\delta\mathbf
  e_u)-\operatorname{SE}_C(\boldsymbol\ell)\right|
\leq\frac{\delta\|P_d\mathbf e_i\|_2}{D\sqrt{n_d(n_d-1)}}.
\label{eq:app-se-reverse-triangle}
\end{equation}
Because $\|P_d\mathbf e_i\|_2^2=1-1/n_d=(n_d-1)/n_d$, this simplifies to
\begin{equation}
\left|\operatorname{SE}_C(\boldsymbol\ell+\delta\mathbf
  e_u)-\operatorname{SE}_C(\boldsymbol\ell)\right|
\leq\frac{\delta}{Dn_d}.
\label{eq:app-se-coordinate-bound}
\end{equation}
Any decrease in the SE penalty is therefore no larger than the increase in
  mean loss, and
\begin{equation}
J_C(\boldsymbol\ell+\delta\mathbf e_u)-J_C(\boldsymbol\ell)
\geq\frac{\delta}{Dn_d}-\frac{\delta}{Dn_d}=0.
\label{eq:app-objective-monotonicity}
\end{equation}
Thus, $J_C$ is non-decreasing in every input loss, including points where the SE
  norm is not differentiable.

\paragraph{Lower bounds and certified pruning.}
Let $\boldsymbol\ell_S^{(m)}$ retain $m$ true losses and set every unobserved entry to
  zero.
KL non-negativity gives $\boldsymbol\ell_S^{(m)}\preceq\boldsymbol\ell_S^{(m+1)}%
  \preceq\boldsymbol\ell_S$, where $\preceq$ denotes elementwise order.
Coordinatewise monotonicity then implies
\begin{equation}
J_C(\boldsymbol\ell_S^{(m)})\leq J_C(\boldsymbol\ell_S^{(m+1)})\leq J_C(S).
\label{eq:app-certified-bound-monotonicity}
\end{equation}
Consequently, $B_{m,C}^*(S)=J_C(\boldsymbol\ell_S^{(m)})$ is a valid, non-decreasing lower bound
  and equals $J_C(S)$ after all inputs are evaluated.
If $B_{m,C}^*(S)>J_{\mathrm{best},C}$, then $J_C(S)\geq B_{m,C}^*(S)>J_{\mathrm{best},C}$.
Terminating the candidate's remaining evaluations cannot discard a configuration that
  improves the current best score.

\subsection{Convergence and Local Optimality}
\label{app:search-local-optimality}

In each round, the search center $S$ is fixed while KVSteer compares its finite swap
  neighborhood $\mathcal N(S)$.
Each candidate is either fully evaluated or eliminated by a true lower bound exceeding the
  score of a fully evaluated incumbent.
Predicted scores only determine evaluation order.
Each scheduled observation evaluates an unseen input, so the comparisons terminate after
  finitely many observations.
When the neighborhood is resolved, its best configuration satisfies
  $S_{\mathrm{best}}\in\operatorname*{arg\,min}_{S'\in\{S\}\cup\mathcal N(S)}J_S(S')$.
If $J_S(S_{\mathrm{best}})<J_S(S)=F(S)$, KVSteer updates the center to $S_{\mathrm{best}}$.
Otherwise, it terminates.
Since $F(S_{\mathrm{best}})\leq J_S(S_{\mathrm{best}})$, every update strictly decreases
  $F$ over the finite feasible space $\mathcal C_k$. Only finitely many updates are possible.
At the final configuration $S^\star$, the termination condition yields
\begin{equation}
J_{S^\star}(S^\star)\leq J_{S^\star}(S'),\qquad\forall S'\in\mathcal N(S^\star).
\label{eq:app-one-swap-local-optimality}
\end{equation}
This is 1-swap local optimality under Paired-SE at the terminal center for the fixed
  calibration set and precision budget.
Changing the center preserves true losses because the calibration inputs and token
  trajectories stay fixed. Scores, bounds, and pruning decisions are recalculated using
  the new center.
\par
\endgroup
\section{Algorithmic Details}
\label{app:algorithmic-details}
\setcounter{equation}{0}

\begingroup
\setlength{\parskip}{4pt}
\clubpenalty=10000
\widowpenalty=10000
\subsection{Overall Algorithm}
\label{app:overall-algorithm}

Algorithm~\ref{alg:kvsteer} initializes the search by evaluating $S_0$ and caching its
  losses and boundary states.
Within each swap neighborhood, configuration-conditioned predictions order candidates, and
  Equation~\eqref{eq:adaptive-input-selection} orders inputs.

\begin{algorithm}[H]
\caption{KVSteer}
\label{alg:kvsteer}
\renewcommand{\algorithmicrequire}{\apphighlight{Require:}}
\renewcommand{\algorithmicensure}{\apphighlight{Ensure:}}
\linespread{1.17}\normalsize
\begin{algorithmic}[1]
\REQUIRE Calibration set $\mathcal U$, $S_0\in\mathcal C_k$, precision budget $k$,
  shrinkage $\rho$
\ENSURE A 1-swap locally optimal $S^\star$ under terminal Paired-SE and exact comparisons
\STATE Evaluate $S_0$ and cache its boundary states and losses
\STATE $S\gets S_0$
\WHILE{true}
    \STATE Construct $\mathcal N(S)$; set $S_{\mathrm{best}}\gets S$ and
      $J_{\mathrm{best},S}\gets F(S)$
    \STATE Retrieve cached losses and recompute bounds under $J_S$
    \STATE Rescore complete candidates, update the incumbent, and recheck all pruning
      conditions at this center
    \STATE Run fixed cross-task probes; update true losses, bounds, incumbent, and
      certified status
    \WHILE{unresolved candidates remain}
        \STATE Update configuration-conditioned predicted scores relative to $S$
        \STATE Select the active candidate $S'$ with the lowest predicted score
        \STATE Select an unseen input $u$ using Equation~\eqref{eq:adaptive-input-%
          selection}
        \STATE Evaluate $\ell_{S',u}$ by suffix replay from the boundary states of $S_0$
        \STATE Cache the true loss and update $B_{m,S}^*(S')$
        \IF{$S'$ is fully evaluated}
            \STATE Update $(S_{\mathrm{best}},J_{\mathrm{best},S})$ if
              $J_S(S')<J_{\mathrm{best},S}$
        \ENDIF
        \STATE Eliminate active candidates with $B_{m,S}^*(S')>J_{\mathrm{best},S}$
    \ENDWHILE
    \IF{$J_{\mathrm{best},S}\geq F(S)$}
        \STATE \textbf{return} $S$
    \ENDIF
    \STATE $S\gets S_{\mathrm{best}}$
\ENDWHILE
\end{algorithmic}
\end{algorithm}

\begin{samepage}
True losses are cached by configuration and input index.
After re-centering, KVSteer retains these losses and recomputes responses, scores, and
  bounds relative to the new center.
The replay reference $S_0$ remains fixed.
\par
\end{samepage}

\subsection{Implementation Details}
\label{app:implementation-details}

\paragraph{Initial probing.}
At the start of each neighborhood batch, KVSteer fixes the first six new candidates in
  deterministic candidate order, or all new candidates if fewer than six are available.
For each selected candidate, it probes at most one input from each task with no existing
  observations, choosing the input with the largest all-Q4 loss.
Completed or certified candidates receive no further probes and are not replaced in the
  fixed probe set.
Thus, a batch uses at most $6D$ forced probes.
Every probe updates the true lower bound and, when a candidate becomes complete, the
  incumbent score.

\pagebreak
\paragraph{Response estimation and scheduling.}
The shrinkage parameter for the task-level loss shift in Section~\ref{sec:certified-search}
  is $\rho=2$.
For each unobserved input, the current center's loss plus the estimated task-level
  response gives a nonnegative surrogate loss.
Measured and surrogate losses jointly determine the predicted candidate score; the
  surrogates also determine expected lower-bound increments for input scheduling.
The current scheduler assigns uniform input costs $c_u=1$ in
  Equation~\eqref{eq:adaptive-input-selection}.
Each scheduling step obtains one true observation, then updates predictions and lower
  bounds.
Predictions do not enter certified pruning.

\paragraph{Deterministic ties and numerical comparisons.}
Candidates are ordered lexicographically by their sorted high-precision group indices, and
  equal predicted scores follow this fixed order.
Ties between probing losses or input priorities use the smaller input index; equal
  complete scores retain the incumbent.
The implementation uses outward-rounded score intervals for pruning, with a guard of
  $10^{-10}+10^{-12}$, and accepts an incumbent update only for a score decrease greater
  than $10^{-12}$ with an interval check.
The exact-comparison guarantee in Appendix~\ref{app:search-local-optimality} is therefore
  distinguished from local optimality up to the implementation's numerical comparison
  tolerance.

\paragraph{State and evidence reuse.}
All candidates replay from boundary states captured under the fixed initial configuration
  $S_0$.
Updating the center changes the response baseline but not the replay reference.
Previously evaluated configuration--input pairs reuse their true losses without further
  inference.

\paragraph{Evaluation cost.}
With $G$ layer groups, $k$ high-precision groups, and $N=|\mathcal U|$ calibration inputs,
  a complete neighborhood requires $Nk(G-k)$ input-level candidate evaluations without
  pruning or evidence reuse.
Certified pruning and cross-round reuse reduce the number of evaluations, while
  shared-prefix reuse reduces the cost of each evaluation.
In the worst case, every candidate still requires all inputs.
\par
\endgroup

\section{Supplementary Experimental Results}
\label{app:supplementary-experiments}
\setlength{\intextsep}{8pt plus 1pt minus 1pt}

\subsection{Cross-Model Evaluation (RQ1)}
\label{app:cross-model-evaluation}

We evaluate KVSteer at an average KV-cache precision of approximately 6~bits on
  five additional sparse MoE models:
  GLM-4.7-Flash~\citep{zai2026glm47flash},
  Gemma-4-26B-A4B-it~\citep{google2026gemma4},
  DeepSeek-V2-Lite-Chat~\citep{deepseek2024v2},
  GPT-OSS-20B~\citep{openai2025gptoss}, and
  OLMoE-1B-7B-0924-Instruct~\citep{muennighoff2025olmoe}.
Tables~\ref{tab:cross-model-kl} and~\ref{tab:cross-model-scores} report the natural KL
  divergence and average downstream task scores, respectively.
Uniform Q4 and Q8 serve as reference configurations, while RA, LS, and KVSteer operate
  under the same precision budget within each model.

\begingroup
\setlength{\tabcolsep}{4pt}
\renewcommand{\arraystretch}{1.22}
\begin{table}[H]
\centering\small
\caption{Cross-model functional preservation measured by natural KL ($\downarrow$).}
\label{tab:cross-model-kl}
\begin{tabular*}{\linewidth}{@{\extracolsep{\fill}}lrrrrrr@{}}
\toprule
\textbf{Model} & \textbf{Avg. Bits} & \textbf{Uniform Q4} & \textbf{Uniform Q8} &
\textbf{RA} & \textbf{LS} & \textbf{KVSteer} \\
\midrule
GLM-4.7-Flash    & 5.957 & 0.17345 & 0.01319 & 0.18928 & 0.09647 & \apphighlight{0.07049} \\
Gemma-4-26B      & 5.964 & 0.30184 & 0.02986 & 0.20788 & 0.20366 & \apphighlight{0.16768} \\
DeepSeek-V2-Lite & 5.926 & 1.61885 & 0.01436 & 1.04396 & 1.28023 & \apphighlight{0.17702} \\
GPT-OSS-20B      & 6.000 & 2.56730 & 0.04152 & 1.03669 & 1.06565 & \apphighlight{0.69009} \\
OLMoE-1B-7B      & 6.000 & 0.15808 & 0.00793 & 0.09850 & 0.10550 & \apphighlight{0.07436} \\
\bottomrule
\end{tabular*}
\end{table}

\begin{table}[H]
\centering\small
\caption{Cross-model downstream performance measured by the average task score (\%, $\uparrow$).}
\label{tab:cross-model-scores}
\begin{tabular*}{\linewidth}{@{\extracolsep{\fill}}lrrrrr@{}}
\toprule
\textbf{Model} & \textbf{Uniform Q4} & \textbf{Uniform Q8} & \textbf{RA} &
\textbf{LS} & \textbf{KVSteer} \\
\midrule
GLM-4.7-Flash    & 61.96 & 67.02 & 65.25 & 66.00 & \apphighlight{67.16} \\
Gemma-4-26B      & 55.41 & 64.28 & 58.69 & 59.17 & \apphighlight{59.75} \\
DeepSeek-V2-Lite &  7.68 & 35.40 &  7.87 &  9.34 & \apphighlight{27.80} \\
GPT-OSS-20B      &  7.75 & 59.04 & 15.32 & 14.77 & \apphighlight{24.62} \\
OLMoE-1B-7B      & 21.67 & 25.27 & 22.35 & 21.12 & \apphighlight{27.35} \\
\bottomrule
\end{tabular*}
\end{table}
\endgroup

\noindent{\small Bold indicates the best result among mixed-precision methods.\par}

\clearpage
\setlength{\intextsep}{3pt plus 1pt minus 1pt}
\setlength{\parskip}{3pt}
\captionsetup[table]{skip=3pt}
\subsection{Evaluation across Precision Pairs (RQ1)}
\label{app:precision-pairs}

To examine whether the benefits of KVSteer extend beyond the Q4/Q8 setting, we
  evaluate three additional precision pairs on Qwen3-30B-A3B-Instruct-2507-FP8:
  Q2/Q4, Q2/Q8, and Q4/Q16, with nominal average KV-cache bit widths of 3, 5,
  and 6~bits, respectively.
For each pair, we compare RA, LS, and KVSteer under the same precision budget and
  evaluate functional fidelity and downstream task performance on 400 test inputs.

\begin{table}[H]
\centering\small
\caption{Functional fidelity and downstream task performance across different KV-cache
  precision pairs.}
\label{tab:precision-pairs}
\renewcommand{\arraystretch}{1.12}
\begin{tabular*}{0.90\linewidth}{@{\extracolsep{\fill}}lclrr@{}}
\toprule
\textbf{Precision Pair} & \textbf{Bits} & \textbf{Method}
  & \textbf{Macro KL} $\downarrow$ & \textbf{Avg. Score (\%)} $\uparrow$ \\
\midrule
Q2/Q4 & 3 & RA & 4.28845 & 0.24 \\
      &   & LS & 4.66945 & 0.32 \\
      &   & KVSteer & \apphighlight{3.07617} & \apphighlight{0.42} \\
\midrule
Q2/Q8 & 5 & RA & 2.76742 & 3.08 \\
      &   & LS & 3.71386 & 0.57 \\
      &   & KVSteer & \apphighlight{0.91512} & \apphighlight{16.70} \\
\midrule
Q4/Q16 & 6 & RA & 0.53257 & 51.29 \\
       &   & LS & \apphighlight{0.19739} & \apphighlight{63.08} \\
       &   & KVSteer & \apphighlight{0.19739} & \apphighlight{63.08} \\
\bottomrule
\end{tabular*}
\end{table}

Table~\ref{tab:precision-pairs} shows that the effectiveness of LS varies across precision pairs.
For Q4/Q16, LS and KVSteer select the same configuration.
For Q2/Q4 and Q2/Q8, however, LS yields higher macro-average KL than RA, whereas
  KVSteer achieves lower KL and higher average task scores than both baselines.
This contrast is consistent with our observations in Section~\ref{sec:routing-effects}:
  local numerical recovery does not always predict end-to-end functional performance.
By evaluating complete precision configurations directly, KVSteer adapts its allocation
  to different precision pairs without relying on a fixed \mbox{layer-wise} sensitivity ranking.

\begin{samepage}
\subsection{Configuration-Level Functional Optimization (RQ2)}
\label{app:configuration-functional-optimization}

We compare LS, SF, and KVSteer on Qwen3-30B-A3B-Instruct-2507-FP8 at 6 bits,
  with six layer groups assigned to Q8 and the remaining six to Q4.
LS ranks groups by local KV reconstruction error reduction, while SF ranks them
  by natural KL reduction under a fixed background configuration.
Both allocate precision according to a static ranking.
KVSteer instead optimizes complete configurations through budget-preserving exchanges.
Table~\ref{tab:configuration-functional-optimization} reports the detailed results
  corresponding to Figure~\ref{fig:rq2-functional-optimization}.
The 6-bit RQ1 KL figures use the same Paired-SE configuration as this table
  (Q8 groups G1, G3, G6, G7, G9, and G10).
The historical fixed-reference variant selects G8 instead of G7.
Both configurations are scored on the same 400 held-out inputs.

\begin{table}[H]
\centering\small
\caption{Natural KL under different precision allocation strategies at 6 bits.}
\label{tab:configuration-functional-optimization}
\renewcommand{\arraystretch}{1.12}
\begin{tabular*}{0.90\linewidth}{@{\extracolsep{\fill}}lrrrrr@{}}
\toprule
\textbf{Method} & \textbf{GSM8K} $\downarrow$ & \textbf{GPQA-M} $\downarrow$ &
  \textbf{CRUX-O} $\downarrow$ & \textbf{RULER} $\downarrow$ & \textbf{Avg.} $\downarrow$ \\
\midrule
LS      & 0.15104 & \apphighlight{0.12103} & 0.09817 & 0.08737 & 0.11440 \\
SF      & 0.15560 & 0.12291 & 0.07185 & 0.07675 & 0.10678 \\
KVSteer & \apphighlight{0.12494} & 0.13657 & \apphighlight{0.06491} & \apphighlight{0.07581} &
  \apphighlight{0.10056} \\
\bottomrule
\end{tabular*}
\end{table}
\end{samepage}

\begin{samepage}
\textbf{Cross-Task Generalization.} On Qwen3-30B-A3B with native FP8 weights, we select 24 of 924 valid 6-bit configurations by a seeded hash order of layer-group assignments. In each fold, we seal the choices using eight calibration inputs from each of three tasks, then evaluate on 32 separate test inputs from the held-out task. Spearman's $\rho$ compares the calibration and held-out rankings. Regret is the gap in held-out natural KL between the chosen configuration and the pool minimum. Random reports the uniform expectation.

\begingroup
\setlength{\intextsep}{4pt}
\begin{table}[H]
\centering\small
\captionsetup{skip=4pt}
\caption{Cross-task generalization of precision allocation criteria.}
\label{tab:cross-task-generalization}
\renewcommand{\arraystretch}{1.08}
\begin{tabular*}{0.90\linewidth}{@{\extracolsep{\fill}}lrrr@{}}
\toprule
\textbf{Method} & \textbf{Macro KL} $\downarrow$ & \textbf{Spearman} $\rho\,\uparrow$ &
  \textbf{Regret} $\downarrow$ \\
\midrule
Random & 0.34179 & \textemdash & 0.22769 \\
LS & 0.14445 & 0.8102 & 0.03034 \\
Functional & \apphighlight{0.13869} & \apphighlight{0.8867} & \apphighlight{0.02458} \\
Functional + Fixed-reference SE & \apphighlight{0.13869} & \apphighlight{0.8867} & \apphighlight{0.02458} \\
\bottomrule
\end{tabular*}
\end{table}
\endgroup

Functional valuation improves rank agreement on the held-out tasks and reduces regret by 18.98\% relative to LS, indicating that it identifies configurations that perform better on tasks excluded from calibration.
\end{samepage}

\begin{samepage}
\textbf{Effect of the Uncertainty Penalty.} At the same 6-bit budget, we compare searches scored by mean functional loss and by Paired-SE. The mean-only replay selects the same final configuration as the historical search with fixed-reference SE, so we use the held-out results for that configuration in Table~\ref{tab:uncertainty-penalty}.

\begin{table}[H]
\centering\small
\caption{Effect of the uncertainty penalty on functional fidelity.}
\label{tab:uncertainty-penalty}
\renewcommand{\arraystretch}{1.08}
\begin{tabular*}{0.90\linewidth}{@{\extracolsep{\fill}}lrrrrr@{}}
\toprule
\textbf{Method} & \textbf{GSM8K} $\downarrow$ & \textbf{GPQA-M} $\downarrow$ &
  \textbf{CRUX-O} $\downarrow$ & \textbf{RULER} $\downarrow$ & \textbf{Avg.} $\downarrow$ \\
\midrule
KVSteer w/o SE & \apphighlight{0.12173} & 0.16908 & \apphighlight{0.05611} & \apphighlight{0.07248} & 0.10485 \\
KVSteer (Paired-SE) & 0.12494 & \apphighlight{0.13657} & 0.06491 & 0.07581 & \apphighlight{0.10056} \\
\bottomrule
\end{tabular*}
\end{table}

Under this calibration setting, adding the Paired-SE penalty reduces mean
  natural KL by 4.09\%, driven primarily by a 19.23\% reduction on GPQA-M.
\end{samepage}

\begin{samepage}
\subsection{Supplementary Search Efficiency Results (RQ3)}
\label{app:prefix-reuse-exactness-rq3}

\textbf{Certified Candidate Evaluation.} We use full scores to verify every early elimination. Table~\ref{tab:certified-elimination-audit} reports the eliminations and verification results for each evaluation strategy.

\begin{table}[H]
\centering\small
\caption{Effectiveness and correctness of certified candidate elimination.}
\label{tab:certified-elimination-audit}
\renewcommand{\arraystretch}{1.08}
\begin{tabular*}{0.90\linewidth}{@{\extracolsep{\fill}}lccc@{}}
\toprule
\textbf{Method} & \textbf{Pruning Decisions} &
  \shortstack{\textbf{Observed Inputs}\\\textbf{Before Elimination} $\downarrow$} &
  \shortstack{\textbf{Incorrect}\\\textbf{Eliminations} $\downarrow$} \\
\midrule
Certified Evaluation & 105 & 19.29/32 & 0 \\
+ Adaptive Scheduling & 105 & 16.45/32 & 0 \\
+ Cross-round Loss Reuse & 105 & 16.45/32 & 0 \\
\bottomrule
\end{tabular*}
\end{table}
\end{samepage}

\begin{samepage}
\textbf{Exactness of Prefix Reuse.} We compare the output distributions from full execution and prefix reuse under the same precision configuration and token trajectory. An independent routing check compares expert selections at each layer and token position during prefill and decode. Table~\ref{tab:prefix-reuse-consistency} reports the numerical and routing consistency results.

\begin{table}[H]
\centering\small
\caption{Numerical and routing consistency between full execution and prefix reuse.}
\label{tab:prefix-reuse-consistency}
\renewcommand{\arraystretch}{1.08}
\begin{tabular*}{0.75\linewidth}{@{\extracolsep{\fill}}lr@{}}
\toprule
\textbf{Verification Metric} & \textbf{Result} \\
\midrule
Paired Execution Evaluations & 3,488 \\
Maximum Absolute KL Error & \apphighlight{0} \\
Logits Hash Mismatches & \apphighlight{0} \\
\midrule[0.25pt]
Independent Routing Verification Pairs & 88 \\
Prefill Routing Comparisons & 6,817,536 \\
Decode Routing Comparisons & 97,152 \\
Total Routing Comparisons & 6,914,688 \\
Expert Set Mismatches & \apphighlight{0} \\
Expert Ordering Mismatches & \apphighlight{0} \\
\bottomrule
\end{tabular*}
\end{table}
\end{samepage}

\begin{samepage}
\textbf{Search Stability across Initial Configurations.} We select initial configurations from a six-variable configuration subspace and allow swaps among all 12 layer groups during search. As Table~\ref{tab:search-stability} shows, initial functional losses vary widely, yet KVSteer converges to the same precision configuration from every tested start. Each terminal configuration passes the one-swap local optimality check under Paired-SE with the terminal search center as the reference.

\begin{table}[H]
\centering\small
\caption{Search stability across different initial configurations.}
\label{tab:search-stability}
\renewcommand{\arraystretch}{1.08}
\begin{tabular*}{0.75\linewidth}{@{\extracolsep{\fill}}lr@{}}
\toprule
\textbf{Metric} & \textbf{Result} \\
\midrule
Number of Initial Configurations & 20 \\
Initial KL (Range) & 0.10572--0.65294 \\
Initial KL (Mean $\pm$ Std.) & 0.36839 $\pm$ 0.24887 \\
Final KL (Mean $\pm$ Std.) & \apphighlight{0.09167} $\pm$ \apphighlight{0.00000} \\
\midrule[0.25pt]
Search Rounds (Mean $\pm$ Std.) & 3.00 $\pm$ 0.65 \\
Input Evaluations (Mean $\pm$ Std.) & 1,370.65 $\pm$ 285.97 \\
Visited Configurations (Mean $\pm$ Std.) & 86.00 $\pm$ 15.57 \\
Distinct Final Configurations & \apphighlight{1} \\
Local Optimality Verification & \apphighlight{20/20} \\
\bottomrule
\end{tabular*}
\end{table}
\end{samepage}

\end{document}